\documentclass[]{style}

\usepackage{amsmath,amssymb,amsthm}
\usepackage{mathtools}
\usepackage{inconsolata}
\usepackage{listings}
\usepackage{tikz}
\usetikzlibrary{arrows.meta,positioning,shapes.geometric,fit,calc,backgrounds}

\definecolor{codecomment}{rgb}{0.18,0.48,0.38}
\definecolor{codekw}{rgb}{0.12,0.28,0.62}

\lstdefinestyle{kaiming}{
    language=Python,
    basicstyle=\ttfamily\fontsize{6.9pt}{8.8pt}\selectfont,
    commentstyle=\color{codecomment}\itshape,
    keywordstyle=\color{codekw}\bfseries,
    showstringspaces=false,
    columns=fullflexible,
    keepspaces=true,
    aboveskip=3pt,
    belowskip=3pt,
    xleftmargin=2pt,
    morekeywords={def,for,in,return,range}
}

\newtheorem{theorem}{Theorem}
\newtheorem{proposition}[theorem]{Proposition}
\theoremstyle{definition}
\newtheorem{example}{Example}
\newtheorem{remark}{Remark}

\newcommand{\E}{\mathbb{E}}
\newcommand{\R}{\mathbb{R}}
\newcommand{\N}{\mathcal{N}}
\newcommand{\KL}{\mathrm{KL}}
\newcommand{\calL}{\mathcal{L}}
\newcommand{\calF}{\mathcal{F}}
\newcommand{\Ptrue}{\mathbb{P}_{\mathrm{true}}}
\newcommand{\Ptheta}{\mathbb{P}_{\theta}}

\title{Laminar Latent Diffusion}

\author[1]{Ivan Oseledets}
\affiliation[1]{AXXX}
\checkdata[Code]{\url{https://github.com/oseledets/laminar-latent-diffusion}}

\abstract{%
Mapping discrete sequences and raw sensory inputs into a single smooth, learnable continuous latent space remains an open challenge: over-regularized embeddings collapse to noise, whereas unconstrained Gaussian-channel autoencoders exhibit \emph{cryptographic Gaussianity}---matching a Gaussian marginal while hiding structure in high-frequency, turbulent codes invisible to any denoiser.
We introduce \textbf{Laminar Latent Diffusion} (\textbf{LLD}), a parameter-free variational framework grounded in an exact identity linking mutual information, denoising error, and stochastic change of measure.
Jointly training an encoder--decoder with a continuous predictor cancels the channel capacity term identically and penalizes \emph{only} what the predictor fails to denoise.
With zero $\beta$-KL weights or anti-collapse heuristics, this single objective eliminates collapse and cryptographic encoding, straightening noisy trajectories into smooth, laminar flows over a well-conditioned, linearly steerable continuous manifold.
Moreover, starting diffusion at a small positive log-SNR $s_{\min} > 0$ yields \textbf{variational power control} (Theorem~\ref{thm:elbo}): without normalization layers or hard power constraints, the encoder learns zero-mean latents whose signal power adapts automatically to the intrinsic entropy of each task, from low-entropy deductive reasoning to open-domain web text.
At web scale on OpenWebText, few-step distilled \textbf{LLD} achieves strong generation perplexity with high lexical diversity while accelerating single-GPU throughput by $25\times$ over autoregressive models and $5.7\times$ over full-sequence discrete diffusion; moreover, its frozen continuous autoencoder transfers \emph{zero-shot} to an unseen web corpus to train a fresh generator from scratch.
Across a single spectrum of block size $B$ and across modalities, the same smooth substrate and exact ELBO unify token-by-token continuous-state autoregressive reasoning ($B=1$), block-causal latent diffusion ($1 < B < L$), global bidirectional diffusion ($B=L$), path-independent joint text--image generation, and a preliminary natural-photography experiment on AFHQ-128 ($4.4\times$ lower FID than an equal-budget pixel Diffusion Transformer trained from scratch).%
}

\begin{document}

\maketitle

\begin{figure}[h!]
\centering
\resizebox{\textwidth}{!}{%
\begin{tikzpicture}[
    font=\small,
    >=Stealth,
    box/.style={
        draw=#1!65!black,
        fill=#1!7,
        rounded corners=4pt,
        thick,
        align=center,
        inner sep=5pt
    },
    card/.style={
        draw=black!35,
        fill=gray!6,
        rounded corners=4pt,
        semithick,
        align=left,
        inner sep=6pt,
        text width=4.72cm,
        minimum height=2.45cm,
        anchor=north
    },
    arr/.style={->, thick, draw=black!75}
]

\node[box=teal, text width=6.4cm, minimum height=2.35cm] (chan) at (0,0) {%
    \textbf{Gaussian Smoothing Trajectory}\\[2pt]
    $Z_s = \alpha_s E_\phi(X) + \sigma_s \eta, \quad s \in [s_{\min}, s_{\max}]$\\[36pt]
    \mbox{}
};
\draw[->, semithick, teal!75!black] ($(chan.center)+(-2.85,-0.68)$) -- ($(chan.center)+(2.85,-0.68)$);
\fill[teal!75!black] ($(chan.center)+(-2.60,-0.68)$) circle (2pt);
\fill[teal!75!black] ($(chan.center)+(2.55,-0.68)$) circle (2pt);
\node[below, font=\scriptsize, inner sep=2pt] at ($(chan.center)+(-1.95,-0.71)$) {$s{=}s_{\min}:\,\N(0,I_D)$};
\node[below, font=\scriptsize, inner sep=2pt] at ($(chan.center)+(2.05,-0.71)$) {$s{=}s_{\max}:\,q_\sigma$};
\draw[->, thick, orange!80!black] ($(chan.center)+(-2.45,-0.54)$) to[bend left=14] node[above, font=\scriptsize, inner sep=2pt, text=orange!75!black] {$f_\theta(Z_s, s) \approx \E[r_s \mid Z_s]$} ($(chan.center)+(2.40,-0.54)$);

\node[box=blue!65!gray, text width=2.85cm, minimum height=2.35cm, left=1.65cm of chan] (disc) {%
    \textbf{Discrete Space}\\[2pt]
    $X \in \{1,\dots,V\}^L$\\[22pt]
    {\scriptsize Singular atoms}
};
\foreach \dx/\dy in {-0.85/-0.18, -0.42/0.02, 0.0/-0.22, 0.42/-0.02, 0.85/-0.16} {
    \fill[blue!60!black] ($(disc.center)+(\dx,\dy)$) circle (2.2pt);
}

\node[box=violet, text width=2.85cm, minimum height=2.35cm, right=1.15cm of chan] (dec) {%
    \textbf{Reconstruction}\\[2pt]
    $D_\psi(X \mid Z_\sigma)$\\[10pt]
    {\scriptsize Pays $\calL_{\mathrm{CE}}^{\mathrm{seq}}(\phi,\psi)$}\\[2pt]
    {\scriptsize No collapse ($E_\phi \not\equiv 0$)}
};

\draw[arr] (disc.east) -- node[above, font=\scriptsize, inner sep=2pt] {$E_\phi$} node[below, font=\scriptsize, align=center, inner sep=2pt, text=black!65] {Thm.~\ref{thm:elbo}} (chan.west);
\draw[arr] (chan.east) -- node[above, font=\scriptsize, inner sep=2pt] {$Z_\sigma$} (dec.west);

\node[draw=orange!75!black, fill=orange!7, rounded corners=5pt, thick, inner sep=7pt, text width=15.5cm, align=center, anchor=north] (bridge) at ($(disc.west)!0.5!(dec.east) + (0,-1.72)$) {%
    \textbf{Exact Parameter-Free Cancellation (Shannon $+$ I-MMSE $+$ Kailath--Girsanov)}\\[5pt]
    {\scriptsize
    $\underbrace{\calL_{\mathrm{prior}}^{(s_{\min})}}_{\textcolor{blue!65!black}{+I(X;Z_{s_{\min}})} + \KL(q_{s_{\min}}\|\N)}
    \;+\;
    \underbrace{\calL_{\mathrm{diff}}^{[s_{\min},s_{\max}]}}_{\textcolor{teal!80!black}{+I(X; Z_\sigma)} \textcolor{blue!65!black}{- I(X;Z_{s_{\min}})} + \KL_{\mathrm{cond}}}
    \;+\;
    \underbrace{\calL_{\mathrm{CE}}^{\mathrm{seq}}}_{H(X) \;\textcolor{teal!80!black}{- I(X; Z_\sigma)} \;+\; \mathrm{DecGap}}$}\\[4pt]
    {\scriptsize $=\; H(X) \;+\; \underbrace{\KL\big(\Ptrue^{[s_{\min},s_{\max}]} \,\|\, \Ptheta^{[s_{\min},s_{\max}]}\big)}_{=\;\KL(q_{s_{\min}}\|\N) \;+\; \KL_{\mathrm{cond}}} \;+\; \mathrm{DecGap}(\phi,\psi)$}\\[5pt]
    {\scriptsize Both $I(X; Z_\sigma)$ and $I(X; Z_{s_{\min}})$ cancel identically; KL terms combine by the chain rule (Thm.~\ref{thm:elbo}).}
};

\draw[->, semithick, dashed, teal!75!black] (chan.south) -- (chan.south |- bridge.north);
\draw[->, semithick, dashed, violet!75!black] (dec.south) -- (dec.south |- bridge.north);

\node[card] (i2) at ($(bridge.south)+(0,-0.55)$) {%
    \textbf{\color{teal!70!black}2.\ Unified Block Spectrum ($B{=}1{\dots}L$)}\\[4pt]
    {\scriptsize One ELBO from step-by-step decoding ($B{=}1$) and block-causal diffusion (clean or \texttt{soft\_emb} context) to global bidirectional denoising ($B{=}L$).}
};
\node[card, anchor=north east] (i1) at ($(i2.north west)+(-0.45,0)$) {%
    \textbf{\color{blue!55!black}1.\ Continuous Tokenizer}\\[4pt]
    {\scriptsize Smooth, transferable substrate for block-parallel \& bidirectional DiTs, few-step DMD distillation, and multimodal/image generators.}
};
\node[card, anchor=north west] (i3) at ($(i2.north east)+(0.45,0)$) {%
    \textbf{\color{violet!75!black}3.\ Probabilistic JEPA \& Waterfilling}\\[4pt]
    {\scriptsize Well-conditioned, linearly steerable latents with variational power control ($s_{\min}{>}0$); resolves deterministic mode averaging without \texttt{SIGReg} or \texttt{stop\_grad}.}
};

\draw[arr, black!55] (i1.north |- bridge.south) -- (i1.north);
\draw[arr, black!55] (bridge.south) -- (i2.north);
\draw[arr, black!55] (i3.north |- bridge.south) -- (i3.north);

\end{tikzpicture}%
}
\caption{\textbf{Laminar Latent Diffusion.} Discrete sequences $X$ are mapped to continuous vectors $E_\phi(X)$ and smoothed along an AWGN channel $Z_s$ on $[s_{\min}, s_{\max}]$. Minimizing $\calL_{\mathrm{CE}}^{\mathrm{seq}} + \calL_{\mathrm{diff}}^{[s_{\min}, s_{\max}]} + \calL_{\mathrm{prior}}^{(s_{\min})}$ cancels both $I(X;Z_\sigma)$ and $I(X;Z_{s_{\min}})$ identically via I-MMSE and Kailath--Girsanov (Theorem~\ref{thm:elbo}), yielding a smooth, unencrypted, well-conditioned latent space with variational power control supporting diverse generative models.}
\label{fig:framework}
\end{figure}
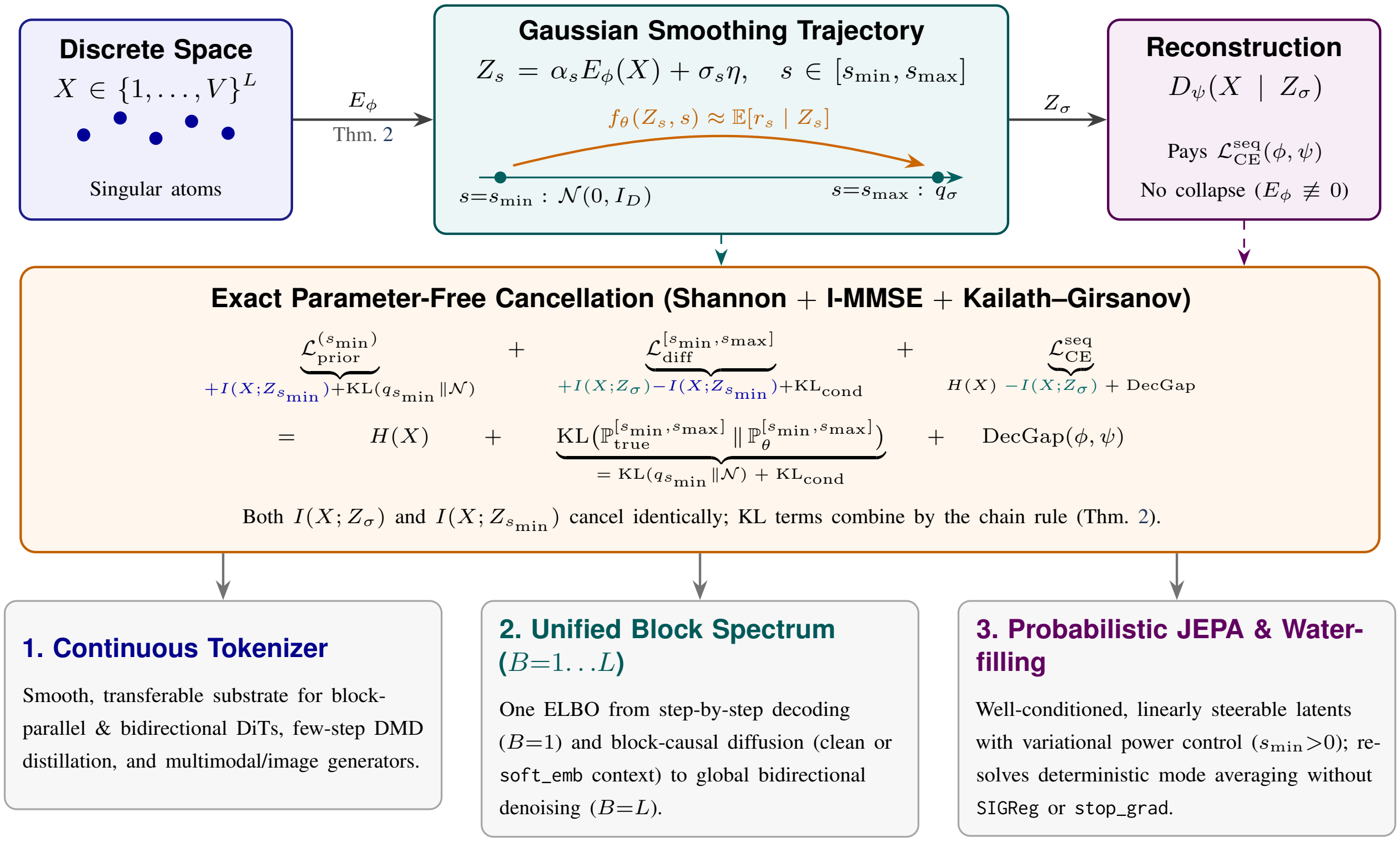

\section{Problem Formulation: From Discrete Entropy to Smooth Continuous Generation}

A central thesis of modern representation learning---articulated in LeCun's continuous world-model program (JEPA)~\cite{lecun2022path} and the \emph{Platonic Representation Hypothesis}~\cite{huh2024platonic}---is that diverse discrete and sensory modalities share an underlying smooth, low-dimensional continuous geometry. Yet realizing this substrate directly from data without collapse regularizers, discrete bottlenecks, or adversarial heuristics has remained an open problem. Formally, let $p(X)$ be a data distribution over discrete token sequences $X = (x_1,\dots,x_L) \in \{1,\dots,V\}^L$ with Shannon entropy $H(X)$. We consider the problem of mapping discrete sequences into continuous vectors via an encoder $E_\phi : \{1,\dots,V\}^L \to \R^D$ paired with a decoder $D_\psi(X \mid Z)$ such that the induced continuous distribution is both \emph{faithful} to $X$ and \emph{smooth} enough to support generative modeling from noise. In our canonical formulation ($s_{\min} > 0$; Theorem~\ref{thm:elbo}), zero mean and adaptive signal power emerge variationally with no BatchNorm or running statistics; the hard centered, unit-power constraint ($\E[E_\phi(X)] = 0$, $\frac{1}{D}\E[\|E_\phi(X)\|_2^2] = 1$) arises as the $s_{\min}=0$ limiting case used in our earlier OpenWebText pretraining runs.

\subsection{The Entropy and Channel-Capacity Trade-Off}
\label{sec:entropy_tradeoff}

Because $X$ is discrete, any deterministic embedding $E_\phi(X)$ induces a singular mixture of Dirac atoms $\sum_x p(x)\,\delta_{E_\phi(x)}$ with infinite Fisher information and undefined score. Passing $E_\phi(X)$ through a variance-preserving additive white Gaussian noise (AWGN) channel~\cite{shannon1948mathematical} parameterized by log-SNR $s \in [0, s_{\max}]$ ($s_{\max} = \ln(1/\sigma^2)$),
\begin{equation}
\label{eq:vp_channel}
    Z_s = \alpha_s E_\phi(X) + \sigma_s \eta, \qquad \alpha_s = \sqrt{1 - e^{-s}}, \quad \sigma_s = e^{-s/2}, \quad \eta \sim \N(0, I_D),
\end{equation}
convolves these discrete atoms into a one-parameter family of smooth densities $(q_s)_{s \in [0, s_{\max}]}$ connecting the standard Gaussian prior $Z_0 \sim \N(0,I_D)$ to the endpoint representation $Z_\sigma \coloneqq Z_{s_{\max}}$.

From an information-theoretic standpoint, transmitting $X$ through $Z_\sigma$ creates a fundamental trade-off governed by the sequence entropy $H(X)$ and the Gaussian channel capacity: for general signal power $P = \E[\|E_\phi\|_2^2]$, the capacity is $\frac{D}{2}\ln\!\big(1 + \frac{\alpha^2 P}{\sigma^2 D}\big)$, which reduces to the nominal unit-power capacity $C_{\mathrm{chan}}(\sigma) = \frac{D}{2}\ln\frac{1}{\sigma^2}$ when $\frac{1}{D}\E[\|E_\phi\|_2^2] = 1$. To reconstruct $X$ faithfully, $Z_\sigma$ must retain $I(X; Z_\sigma) \approx H(X)$ nats of information, which requires $C_{\mathrm{chan}}(\sigma) > H(X)$. Conversely, if $C_{\mathrm{chan}}(\sigma)$ exceeds the uncoded memoryless token entropy $\sum_{t=1}^L H(x_t)$, the encoder can transmit each token in isolation without learning sequence-level structure. Operating in the \emph{Shannon-compressible regime}
\begin{equation}
\label{eq:shannon_regime}
    H(X) < C_{\mathrm{chan}}(\sigma) < \sum_{t=1}^L H(x_t)
\end{equation}
forces $E_\phi$ to compress cross-token dependencies into the continuous geometry, while $H(X)$ sets the exact irreducible floor of the combined encoding--decoding objective (Proposition~\ref{prop:shannon_id}).

\subsection{From Representation to Generation: Formalizing $\calF$-Smoothness}
\begin{figure}[t]
\centering
\includegraphics[width=\textwidth]{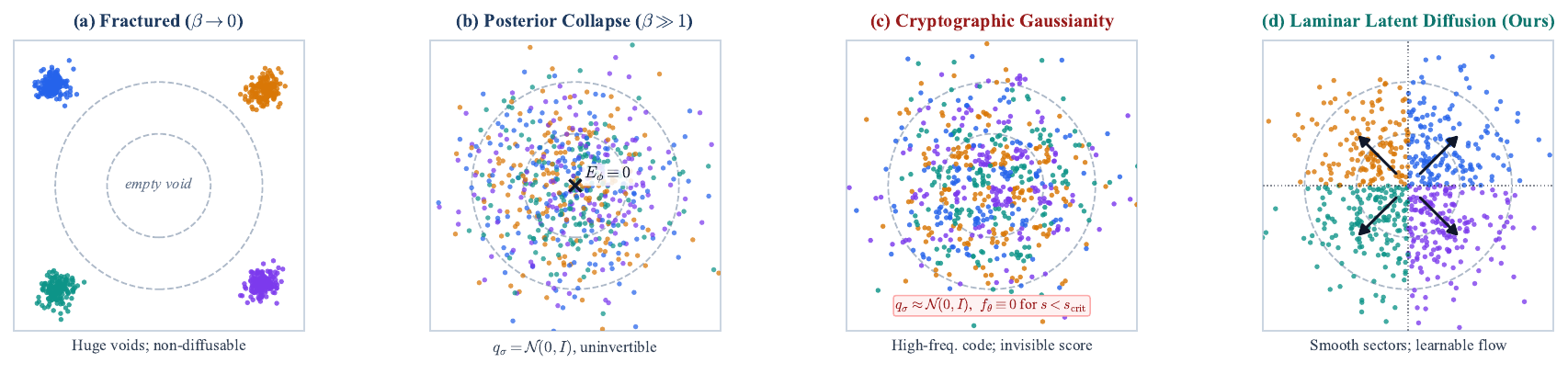}
\caption{\textbf{2D geometric intuition for continuous latent failure modes vs.\ Laminar Latent Diffusion} (four semantic classes under AWGN smoothing; dashed circles show $\N(0,I_2)$ contours). \textbf{(a)}~Too little regularization leaves isolated islands with empty voids. \textbf{(b)}~Strong $\beta$-KL collapses $E_\phi \equiv 0$, making decoding impossible. \textbf{(c)}~Unconstrained Gaussian-channel coding hides classes in a high-frequency Soft-Covering pattern whose marginal matches $\N(0,I_2)$ while the score vanishes for $s < s_{\mathrm{crit}}$. \textbf{(d)}~Laminar Latent Diffusion forms smooth, contiguous sectors with a low-frequency, easily learnable velocity field.}
\label{fig:failure_modes}
\end{figure}

Classical continuous-latent approaches such as variational autoencoders~\cite{kingma2014auto,bowman2016generating} regularize $q_\sigma$ with a static marginal penalty $\beta\,\KL(q_\sigma \,\|\, \N(0,I_D))$. This criterion suffers from two structural flaws (illustrated in Figure~\ref{fig:failure_modes}): tuning $\beta$ balances fractured representations against posterior collapse ($E_\phi \equiv 0$), and---far more subtly---marginal Gaussianity does \emph{not} imply learnable generation.

Indeed, a continuous representation is only useful for generation if we can sample $Z_\sigma \sim q_\sigma$ starting from pure noise $Z_0 \sim \N(0,I_D)$ and then decode $X \sim D_\psi(\cdot \mid Z_\sigma)$. In continuous generative modeling~\cite{song2021score}, sampling reverses the Gaussian smoothing trajectory~\eqref{eq:vp_channel} from $s=0$ to $s=s_{\max}$ by integrating a learned velocity or score predictor $f_\theta(Z_s, s) \in \calF$. However, by the Wyner / Han--Verd\'u Soft Covering Lemma~\cite{wyner1975common,han1993approximation}, a capacity-achieving sphere-packing codebook achieves $\KL(q_\sigma \| \N(0,I_D)) \to 0$ precisely by concealing all sequence structure in exponentially high-frequency boundaries near $s \to s_{\max}$, making the conditional score field indistinguishable from white noise to any bounded-capacity generator $f_\theta \in \calF$.

We therefore formalize a continuous embedding $(E_\phi, D_\psi)$ as \textbf{faithful and $\calF$-smooth} when two intrinsic divergences vanish simultaneously for a generative predictor $f_\theta \in \calF$ operating along the Gaussian channel~\eqref{eq:vp_channel}:
\begin{enumerate}
    \item \textbf{Decoding faithfulness:} the conditional approximation gap $\mathrm{DecGap}(\phi,\psi) \coloneqq \E_{q_\sigma}\!\big[\KL(p(X \mid Z_\sigma) \,\|\, D_\psi(X \mid Z_\sigma))\big]$;
    \item \textbf{Path-space smoothness (generability):} let $\Ptrue$ be the \emph{marginal} path law of the noisy latent trajectory $(Z_s)_{s \in [0, s_{\max}]}$ obtained by integrating out $X \sim p(X)$ (so $\Ptrue$ depends on the encoder $\phi$, not on any single sample $X$), and let $\Ptheta$ be the generative path law produced by $f_\theta \in \calF$ starting from pure noise $Z_0 \sim \N(0,I_D)$. Generability is governed directly by the path-space KL divergence $\KL(\Ptrue \,\|\, \Ptheta)$~\cite{kailath1968innovations,girsanov1960transforming,liptser1977statistics,song2021score}.
\end{enumerate}

\subsection{The Method in Two Lines and Guiding Questions}
For any finite-energy encoder ($\E[\|E_\phi(X)\|_2^2] = P < \infty$) and any $0 \le s_{\min} < s_{\max}$, define the $v$-prediction target $r_s \coloneqq \sigma_s E_\phi(X) - \alpha_s \eta$ (so $\E[\|r_s\|_2^2] = \sigma_s^2 P + \alpha_s^2 D$) and train $(E_\phi, D_\psi, f_\theta)$ jointly on the single parameter-free objective
\begin{equation}
\label{eq:intro_loss}
\begin{aligned}
    \calL(\phi, \psi, \theta)
    &\coloneqq \underbrace{\E_{X,\eta}\!\big[-\ln D_\psi(X \mid Z_\sigma)\big]}_{\calL_{\mathrm{CE}}^{\mathrm{seq}}(\phi,\psi)}
    \;+\;
    \underbrace{\frac{s_{\max}-s_{\min}}{2}\,\E_{s \sim \mathrm{Unif}[s_{\min}, s_{\max}],\, X,\, \eta}\!\left[\big\|r_s - f_\theta(Z_s, s)\big\|_2^2\right]}_{\calL_{\mathrm{diff}}^{[s_{\min}, s_{\max}]}(\phi,\theta)} \\
    &\quad +\;
    \underbrace{\E_X\!\Big[\KL\big(q(Z_{s_{\min}} \mid X) \,\|\, \N(0,I_D)\big)\Big]}_{\calL_{\mathrm{prior}}^{(s_{\min})}(\phi)},
\end{aligned}
\end{equation}
where $\calL_{\mathrm{prior}}^{(s_{\min})} \equiv 0$ identically at $s_{\min}=0$ (overview in Figure~\ref{fig:framework}). Why does~\eqref{eq:intro_loss} require no $\beta$-KL weight? Combining Shannon's channel identity~\cite{shannon1948mathematical}, the I-MMSE relation~\cite{guo2005immse}, and Kailath--Girsanov path divergence~\cite{kailath1968innovations,girsanov1960transforming,liptser1977statistics} decomposes the three terms into aligned identities (Theorem~\ref{thm:elbo}):
\begin{align}
\label{eq:intro_cancel}
    \calL_{\mathrm{CE}}^{\mathrm{seq}}(\phi, \psi) &= H(X) \;\textcolor{teal!80!black}{-\; I(X;\, Z_\sigma)} \;+\; \mathrm{DecGap}(\phi, \psi), \nonumber\\
    \calL_{\mathrm{diff}}^{[s_{\min}, s_{\max}]}(\phi, \theta) &= \phantom{H(X)} \;\textcolor{teal!80!black}{+\; I(X;\, Z_\sigma)} \;\textcolor{blue!65!black}{-\; I(X;\, Z_{s_{\min}})} \;+\; \KL_{\mathrm{cond}}, \nonumber\\
    \calL_{\mathrm{prior}}^{(s_{\min})}(\phi) &= \phantom{H(X)} \;\textcolor{blue!65!black}{+\; I(X;\, Z_{s_{\min}})} \;+\; \KL(q_{s_{\min}} \,\|\, \N(0,I_D)),
\end{align}
where $\KL_{\mathrm{cond}}$ is the conditional path KL given $Z_{s_{\min}} \sim q_{s_{\min}}$.
Adding the three lines cancels both $I(X; Z_\sigma)$ and $I(X; Z_{s_{\min}})$ \emph{identically}, and combines the two KL terms by the chain rule into the exact parameter-free ELBO
\begin{equation}
\label{eq:intro_bridge}
    \calL(\phi,\psi,\theta)
    = H(X) + \underbrace{\KL\big(\Ptrue^{[s_{\min}, s_{\max}]} \,\|\, \Ptheta^{[s_{\min}, s_{\max}]}\big)}_{\text{path-space smoothness gap}} + \underbrace{\mathrm{DecGap}(\phi,\psi)}_{\text{faithfulness gap}}.
\end{equation}
By the data-processing inequality along $Z_{s_{\min}} \sim \N(0,I_D) \xrightarrow{\Ptheta} Z_\sigma \xrightarrow{D_\psi} X$, the generated sequence distribution $p_{\mathrm{gen}}(X) = \int q_\theta(z)\, D_\psi(X \mid z)\, dz$ satisfies $\KL\big(p(X) \,\|\, p_{\mathrm{gen}}(X)\big) \le \KL(\Ptrue^{[s_{\min}, s_{\max}]} \,\|\, \Ptheta^{[s_{\min}, s_{\max}]}) + \mathrm{DecGap}(\phi,\psi)$, so minimizing~\eqref{eq:intro_loss} directly drives $p_{\mathrm{gen}}(X) \to p(X)$. Because gradients from $\calL_{\mathrm{diff}}^{[s_{\min}, s_{\max}]}$ and $\calL_{\mathrm{prior}}^{(s_{\min})}$ flow directly through $E_\phi$, the encoder is never penalized for low-frequency, learnable non-Gaussianity and is penalized \emph{only} for structure that $f_\theta$ fails to denoise---simultaneously eliminating posterior collapse and cryptographic Gaussianity (Section~\ref{sec:theory}). For $s_{\min} > 0$, $\calL_{\mathrm{prior}}^{(s_{\min})}$ additionally provides variational power control without normalization layers.

Crucially, the generative predictor $f_\theta$ in~\eqref{eq:intro_loss} spans a \textbf{single spectrum parameterized by block size $B$}, rather than two separate theories: at $B=1$, \textbf{Continuous-State AR} (\texttt{AR-IMMSE}) factorizes generation token-by-token through a softmax-free causal Transformer trunk; at $1 < B < L$, \textbf{Block-Causal Latent Diffusion} (\texttt{v2}) generates multi-token blocks in parallel conditioned on filtered past context (via clean discrete tokens or differentiable \texttt{soft\_emb} embeddings) and optional Tweedie self-conditioning; and at $B=L$, \textbf{Bidirectional Diffusion} (\texttt{diff\_immse}) denoises the entire sequence or grid simultaneously. Standard continuous distillation methods apply directly to achieve few-step generation. Figure~\ref{fig:pseudocode} summarizes training and inference in a few lines of PyTorch-style code.

\paragraph{Guiding Questions.}
This unified formulation leads directly to the four empirical questions answered in Section~\ref{sec:exp}:
\begin{itemize}
    \item \textbf{Q1 (Web-Scale Generation \& Transfer, Section~\ref{sec:exp_lm}):} Can a single parameter-free ELBO train block-parallel continuous diffusion at web scale with fast few-step distillation, and does the learned codec transfer \emph{zero-shot} to an unseen web corpus?
    \item \textbf{Q2 (Geometry of the Learned Manifold, Section~\ref{sec:owt_geometry}):} Is the learned web-scale manifold laminar, transferable across corpora, locally structured, and linearly steerable?
    \item \textbf{Q3 (Reasoning, the JEPA Paradox \& Global Constraints, Section~\ref{sec:exp_reason}):} Under the exact same $s_{\min}$-prior ELBO, does probabilistic latent prediction resolve deterministic mode averaging on deductive and planning tasks, while bidirectional diffusion solves global constraints?
    \item \textbf{Q4 (Beyond Single-Sequence Text, Section~\ref{sec:image_wf}):} Do preliminary experiments confirm that the same parameter-free objective extends to joint text--image generation (\emph{Colored Shapes}) and natural photography (\emph{AFHQ-128})?
\end{itemize}

\begin{figure}[t]
\centering
\begin{minipage}[t]{0.485\textwidth}
\vspace{0pt}
\hrule height 0.8pt
\vspace{2.5pt}
\noindent{\small\textbf{Algorithm 1:} Training (Parameter-Free ELBO)}
\vspace{2pt}
\hrule height 0.4pt
\begin{lstlisting}[style=kaiming]
# E, D: encoder & decoder; f: velocity net
# s_min > 0: batch-free prior; s_max = -2*log(sigma)

def train_step(x):
    # 1. Encode latent representation
    e = E(x)

    # 2. Endpoint AWGN & discrete decoding
    z_sig = sqrt(1 - sigma**2) * e + sigma * randn_like(e)
    loss_ce, logits, h_dec = D(z_sig, target=x) # no skip in AR

    # 3. Multi-SNR trajectory on [s_min, s_max]
    s = uniform(s_min, s_max, size=...)  # M=4 bins in AR
    a, sig = sqrt(1 - exp(-s)), exp(-0.5 * s)
    eps = randn_like(e)
    z_s = a * e + sig * eps
    r_s = sig * e - a * eps

    # 4. Context & exact ELBO (Theorem 2 & Prop. 3)
    ctx = build_ctx(logits, h_dec)       # soft_emb/Kailath
    err = (r_s - f(z_s, s, ctx)).pow(2).sum((-2, -1))
    loss_diff = 0.5 * (s_max - s_min) * err
    a2_min, sig2_min = 1 - exp(-s_min), exp(-s_min)
    dim = e[0].numel()                   # dim = K * d_lat
    loss_prior = 0.5 * (a2_min * e.pow(2).sum((-2, -1))
                        + dim * (sig2_min - 1 + s_min))

    return (loss_ce + loss_diff + loss_prior).mean()
\end{lstlisting}
\hrule height 0.8pt
\end{minipage}
\hfill
\begin{minipage}[t]{0.485\textwidth}
\vspace{0pt}
\hrule height 0.8pt
\vspace{2.5pt}
\noindent{\small\textbf{Algorithm 2:} Inference (Diffusion \& State-Space AR)}
\vspace{2pt}
\hrule height 0.4pt
\begin{lstlisting}[style=kaiming]
# Shared angular 2nd-order Heun PF-ODE sampler
def heun_ode(ctx, steps, tau=1.0, self_cond=True):
    z = tau * randn(...)
    phi_min = arccos(exp(-0.5 * s_min))
    dphi = (arccos(sigma) - phi_min) / steps
    e_hat = zeros_like(z)                # Tweedie SC
    for k in range(steps):
        s0 = -2 * log(cos(phi_min + k * dphi))
        s1 = -2 * log(cos(phi_min + (k + 1) * dphi))
        v1 = f(z, s0, ctx, e_hat if self_cond else None)
        e1 = sin(phi_min + k*dphi)*z + cos(phi_min + k*dphi)*v1
        v2 = f(z + dphi * v1, s1, ctx, e1 if self_cond else None)
        z = z + 0.5 * dphi * (v1 + v2)
        e_hat = e1
    return z

# Mode A: Block-Parallel Diffusion (soft_emb ctx)
def sample_diffusion(prompt, n_blocks):
    ctx = tok_emb(prompt)
    for _ in range(n_blocks):
        z_blk = heun_ode(ctx, steps=4, tau=1.0)
        logits = D.decode(z_blk, ctx)    # parallel block
        ctx = concat(ctx, probs(logits) @ tok_emb.weight)

# Mode B: Continuous-State AR (B=1)
def sample_ar(L, tau=1.0):
    h_dec = []                           # Kailath memory
    for _ in range(L):
        h_t = trunk(h_dec)               # softmax-free!
        z_t = heun_ode(h_t, steps=2, tau=tau)
        x_t, h_new = D.decode_step(z_t, h_dec)
        h_dec.append(h_new)
\end{lstlisting}
\hrule height 0.8pt
\end{minipage}
\caption{PyTorch-style pseudocode for \textbf{Laminar Latent Diffusion} training (left) and inference across both generative families (right). Both block-parallel diffusion and continuous-state AR share the exact same parameter-free ELBO and non-singular angular Heun sampler.}
\label{fig:pseudocode}
\end{figure}

\clearpage
\section{Theory: The Laminar Latent Diffusion Identity}
\label{sec:theory}

\subsection{Why Static Gaussianity Fails---and How Path-Space KL Fixes It}

The whole story of Laminar Latent Diffusion comes down to a single swap: replace a \emph{static} penalty on the endpoint density $q_\sigma$ with a \emph{path-space} penalty on the denoising trajectory from pure noise to $q_\sigma$.

\paragraph{Step 1: What a plain Gaussian-channel autoencoder actually optimizes.}
Send a unit-power embedding $E_\phi(X) \in \R^D$ ($\E[\|E_\phi\|_2^2]=D$) through the AWGN channel~\eqref{eq:vp_channel} at noise $\sigma \in (0,1)$, and decode it with any conditional model $D_\psi(X \mid Z_\sigma)$ with tractable log-likelihood. Writing $C_{\mathrm{chan}}(\sigma) = \frac{D}{2}\ln\frac{1}{\sigma^2}$, Shannon's channel identity states exactly what reconstruction minimizes:

\begin{proposition}[Shannon Gaussian-Channel Identity]
\label{prop:shannon_id}
For any encoder $E_\phi$ with $\E[\|E_\phi(X)\|_2^2] = D$ and any conditional decoder $D_\psi(X \mid Z_\sigma)$,
\begin{equation}
\label{eq:shannon_id}
    \calL_{\mathrm{CE}}^{\mathrm{seq}}(\phi, \psi) + C_{\mathrm{chan}}(\sigma)
    = H(X) + \KL\big(q_\sigma(Z) \,\|\, \N(0, I_D)\big)
      + \mathrm{DecGap}(\phi,\psi),
\end{equation}
where $\calL_{\mathrm{CE}}^{\mathrm{seq}}(\phi,\psi) = \E_{X, \eta}\!\big[-\ln D_\psi(X \mid Z_\sigma)\big]$ and $\mathrm{DecGap}(\phi,\psi) \coloneqq \E_{q_\sigma}\!\big[\KL\big(p(X \mid Z_\sigma) \,\|\, D_\psi(X \mid Z_\sigma)\big)\big] \ge 0$ (proof in \hyperref[app:proof_prop1]{Appendix~\ref{app:proof_prop1}}). For general signal power $P = \E[\|E_\phi\|_2^2]$, an additive term $\frac{\alpha^2}{2}(P - D)$ enters the left-hand side, recovering the degenerate $s_{\min} = s_{\max}$ case of Theorem~\ref{thm:elbo}.
\end{proposition}

\begin{figure}[t]
\centering
\includegraphics[width=0.98\textwidth]{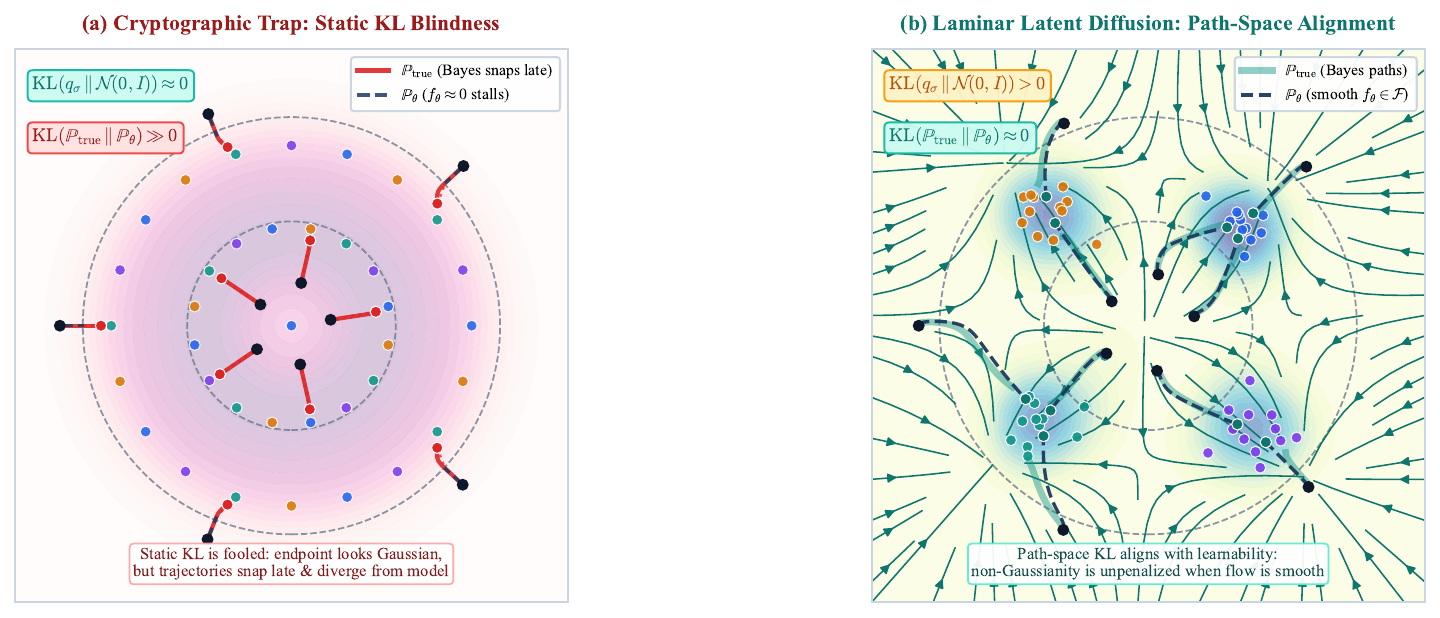}
\caption{\textbf{Static marginal KL vs.\ path-space KL in 2D.} \textbf{(a)}~Under a cryptographic codebook, the endpoint density $q_\sigma$ matches $\N(0,I_2)$ ($\KL(q_\sigma\|\N(0,I)) \approx 0$), fooling static regularization even though Bayes trajectories $\Ptrue$ (red) snap late onto scrambled atoms and diverge from $\Ptheta$ ($\KL(\Ptrue\|\Ptheta) \gg 0$). \textbf{(b)}~Under Laminar Latent Diffusion, non-Gaussian semantic lobes ($\KL(q_\sigma\|\N(0,I)) > 0$) remain unpenalized whenever the velocity field is smooth and laminar, aligning $\Ptheta$ with $\Ptrue$ ($\KL(\Ptrue\|\Ptheta) \approx 0$).}
\label{fig:kl_static_vs_path}
\end{figure}

At first glance,~\eqref{eq:shannon_id} looks ideal: it prevents posterior collapse whenever $\mathcal{D}$ cannot represent $p(X)$ unconditionally ($\inf_{D_\psi \in \mathcal{D}}\KL(p(X)\|D_\psi(X)) > 0$, since $E_\phi \equiv 0$ leaves $Z_\sigma$ independent of $X$), and it pushes $q_\sigma$ toward $\N(0, I_D)$ with zero $\beta$ weights. Yet when we trained a standard Rectified Flow Matching network~\cite{lipman2023flow} on frozen latents from such an autoencoder, \textbf{it saw pure white noise}: its training MSE stalled at the $v^* \equiv 0$ limit, $\mathrm{MSE}_{\mathrm{FM}}(0) = \int_0^1 \frac{dt}{(1-t)^2 + t^2} = \frac{\pi}{2} \approx 1.5708$, and sampling produced unconditioned gibberish (Figure~\ref{fig:kl_static_vs_path}a). The following minimal example illustrates this undesirable behavior analytically: it constructs a code that satisfies decoding and looks perfectly Gaussian under~\eqref{eq:shannon_id}, yet remains invisible to any bounded-capacity denoiser until an abrupt cliff near $s_{\max}$.

\begin{example}[The Random-Codebook Cliff]
\label{ex:crypto}
For a unit-power code ($\E[\|E\|_2^2] = D$), let $\mathrm{mmse}_E(s) \coloneqq \E\big[\|E - \E[E\mid Z_s]\|_2^2\big]$ and $\mathrm{mmse}_r(s) \coloneqq \E\big[\|r_s - \E[r_s\mid Z_s]\|_2^2\big] = e^s\,\mathrm{mmse}_E(s)$ denote the minimum mean-squared errors of an ideal Bayes denoiser at log-SNR $s$ (so $\frac{1}{D}\mathrm{mmse}_r(s) = 1$ means the denoiser sees pure noise). Let $X$ be uniform on $M = \lceil e^{DR}\rceil$ messages ($H(X) = DR$, rate $R$ nats/dim) over a channel with $s_{\max} > 2R$:
\begin{itemize}
    \item \emph{Random Gaussian codebook (unlearnable):} Draw $\{E(1),\dots,E(M)\} \stackrel{\mathrm{i.i.d.}}{\sim} \N(0,I_D)$. Decoding succeeds as $D\to\infty$, yet by the Soft Covering Lemma~\cite{wyner1975common,han1993approximation}, for every $s < 2R$ the smoothed density is exponentially close to $\N(0,I_D)$. The velocity field vanishes until snapping abruptly at $s_{\mathrm{crit}} = 2R$:
    \begin{equation}
    \label{eq:soft_cover_cliff}
        \frac{1}{D}\,\mathrm{mmse}_E(s) \to e^{-s}\,\mathbf{1}\{s < 2R\}
        \qquad\Longleftrightarrow\qquad
        \frac{1}{D}\,\mathrm{mmse}_r(s) \to \mathbf{1}\{s < 2R\}.
    \end{equation}
    Any bounded-capacity denoiser $f_\theta \in \calF$ stalls at $f_\theta \equiv 0$ and incurs a strictly positive path-space penalty $\lim_{D\to\infty}\frac{1}{D}\KL(\Ptrue\|\Ptheta) = \frac{1}{2}\int_{2R}^{s_{\max}} ds = \frac{s_{\max}}{2} - R = \frac{C_{\mathrm{chan}}(\sigma)-H(X)}{D} > 0$.
    \item \emph{Smooth covariance code (learnable):} If instead $E \sim \N(0,\Sigma)$ ($\frac{1}{D}\mathrm{tr}(\Sigma)=1$), then $\frac{1}{D}\mathrm{mmse}_E(s) = \frac{1}{D}\sum_k \frac{\lambda_k}{1+(e^s-1)\lambda_k}$ decays smoothly from $s=0$ and the optimal denoiser is linear, so $\KL(\Ptrue\|\Ptheta) = 0$.
\end{itemize}
\end{example}

Static KL~\eqref{eq:shannon_id} is blind to this difference: it rewards matching $\N(0,I_D)$ at the endpoint even if all sequence structure is buried behind an unlearnable high-frequency cliff (Figure~\ref{fig:kl_static_vs_path}a).

\paragraph{Step 2: Look at the whole trajectory, not just the endpoint.}
Embed the channel into a continuous-time Brownian observation process on SNR time $u \in [\gamma_{\min}, \gamma_{\max}]$ ($\gamma_{\min} \coloneqq e^{s_{\min}} - 1$, $\gamma_{\max} \coloneqq \sigma^{-2} - 1$; reducing to $W_0 = 0$ at $s_{\min} = 0$), with $(B_u)_{u\ge 0}$ independent of $X$:
\begin{equation}
\label{eq:brownian_obs}
    W_u \coloneqq u E_\phi(X) + B_u, \qquad u \in [0, \gamma_{\max}].
\end{equation}
Rescaling $W_u$ under the log-SNR clock $s = \ln(1+u) \in [0, s_{\max}]$ recovers the variance-preserving channel~\eqref{eq:vp_channel}: $Z_s = W_u / \sqrt{u(u+1)} \stackrel{d}{=} \alpha_s E_\phi(X) + \sigma_s\eta$, with $Z_{s_{\max}} = Z_\sigma$ and $I(X; Z_\sigma) = I(E_\phi(X); W_{\gamma_{\max}})$. Integrating out $X \sim p(X)$ defines the \emph{unconditional} marginal path law $\Ptrue$ of $(W_u)$, which depends on $\phi$ and $p(X)$---never on a single sample $X$. By Kailath's innovations theorem~\cite{kailath1968innovations}, subtracting the best prediction of each increment given the past leaves a fresh standard Brownian motion $\bar{B}_u$ (since $B_u$ has independent increments, $\E[E_\phi(X)\mid \calF_u^W] = \E[E_\phi(X)\mid W_u]$), so $\Ptrue$ satisfies the closed SDE $dW_u = \E[E_\phi(X)\mid W_u]\,du + d\bar{B}_u$. This puts $\Ptrue$ in the exact same SDE form as the generative law $\Ptheta$ initialized at $u=\gamma_{\min}$ from $Z_{s_{\min}} \sim \N(0,I_D)$ (reducing to $W_0 = 0$ at $s_{\min}=0$) by $dW_u = \hat{E}_\theta(W_u, u)\,du + d\tilde{B}_u$, allowing Girsanov's theorem to compare them directly.

\begin{theorem}[The General Laminar Latent Diffusion Identity]
\label{thm:elbo}
Let $E_\phi : \{1,\dots,V\}^L \to \R^D$ be \emph{any} encoder of finite energy ($\E[\|E_\phi(X)\|_2^2] < \infty$, with no centering or hard power constraint), fix any $0 \le s_{\min} < s_{\max}$ with $\sigma_{\min}^2 = e^{-s_{\min}}$ and $\alpha_{\min}^2 = 1 - e^{-s_{\min}}$, and let $r_s \coloneqq \sigma_s E_\phi(X) - \alpha_s \eta$. For any predictor $f_\theta(Z_s, s) \in \R^D$, define
\begin{equation}
\label{eq:ldiff}
    \calL_{\mathrm{diff}}^{[s_{\min}, s_{\max}]}(\phi, \theta)
    \coloneqq \frac{s_{\max} - s_{\min}}{2}\,\E_{s \sim \mathrm{Unif}[s_{\min}, s_{\max}],\, X,\, \eta}\!\left[\big\|r_s - f_\theta(Z_s, s)\big\|_2^2\right],
\end{equation}
the exact Gaussian prior term at $s_{\min}$,
\begin{equation}
\label{eq:smin_prior}
\begin{aligned}
    \calL_{\mathrm{prior}}^{(s_{\min})}(\phi)
    &\coloneqq \E_X\!\Big[\KL\big(\N(\alpha_{\min} E_\phi(X),\, \sigma_{\min}^2 I_D) \,\|\, \N(0, I_D)\big)\Big] \\
    &= \frac{1}{2}\,\E_X\!\Big[\alpha_{\min}^2\|E_\phi(X)\|_2^2 + D\big(\sigma_{\min}^2 - 1 + s_{\min}\big)\Big],
\end{aligned}
\end{equation}
(which vanishes identically at $s_{\min}=0$: $\calL_{\mathrm{prior}}^{(0)} \equiv 0$, $q_0 = \N(0,I_D)$), and set $\hat{E}_\theta(W_u, u) \coloneqq \alpha_s Z_s + \sigma_s f_\theta(Z_s, s)$. Then for every $(\phi, \psi, \theta)$, both $I(X; Z_{s_{\max}})$ and $I(X; Z_{s_{\min}})$ cancel identically, yielding the exact parameter-free ELBO:
\begin{equation}
\label{eq:anti_enc}
    \calL_{\mathrm{CE}}^{\mathrm{seq}}(\phi,\psi) + \calL_{\mathrm{diff}}^{[s_{\min}, s_{\max}]}(\phi,\theta) + \calL_{\mathrm{prior}}^{(s_{\min})}(\phi)
    = H(X) + \KL\big(\Ptrue^{[s_{\min}, s_{\max}]} \,\|\, \Ptheta^{[s_{\min}, s_{\max}]}\big) + \mathrm{DecGap}(\phi,\psi),
\end{equation}
where $\Ptheta^{[s_{\min}, s_{\max}]}$ is the unconditional generative path law initialized from $Z_{s_{\min}} \sim \N(0, I_D)$, satisfying the KL chain-rule decomposition
\[
    \KL\big(\Ptrue^{[s_{\min}, s_{\max}]} \,\|\, \Ptheta^{[s_{\min}, s_{\max}]}\big)
    = \KL\big(q_{s_{\min}} \,\|\, \N(0, I_D)\big)
      + \E_{Z_{s_{\min}} \sim q_{s_{\min}}}\!\Big[\KL\big(\Ptrue(\cdot \mid Z_{s_{\min}}) \,\|\, \Ptheta(\cdot \mid Z_{s_{\min}})\big)\Big].
\]
\end{theorem}
\noindent\emph{Proof sketch.} Orthogonality in SNR time $u \in [\gamma_{\min}, \gamma_{\max}]$ splits $\calL_{\mathrm{diff}}^{[s_{\min}, s_{\max}]}$ into $I(X; Z_{s_{\max}}) - I(X; Z_{s_{\min}})$ (I-MMSE~\cite{guo2005immse}) plus the conditional path KL given $Z_{s_{\min}}$ (Kailath--Girsanov~\cite{kailath1968innovations,girsanov1960transforming,liptser1977statistics}); adding $\calL_{\mathrm{prior}}^{(s_{\min})} = I(X; Z_{s_{\min}}) + \KL(q_{s_{\min}}\|\N(0,I_D))$ cancels $I(X; Z_{s_{\min}})$ and completes the unconditional path KL by the chain rule, while adding $\calL_{\mathrm{CE}}^{\mathrm{seq}}$ cancels $I(X; Z_{s_{\max}})$ (\hyperref[app:proof_thm2]{Appendix~\ref{app:proof_thm2}}).

\paragraph{Step 3: Immediate consequences and the two regimes ($s_{\min} > 0$ vs.\ $s_{\min} = 0$).}
Identity~\eqref{eq:anti_enc} replaces the static term $\KL(q_\sigma\|\N(0,I_D))$ in~\eqref{eq:shannon_id} with the unconditional path-space divergence $\KL(\Ptrue^{[s_{\min}, s_{\max}]}\|\Ptheta^{[s_{\min}, s_{\max}]})$, while keeping zero $\beta$ hyperparameters:
\begin{enumerate}
    \item \emph{Direct generation guarantee:} By the data-processing inequality, $\KL(p(X)\,\|\,p_{\mathrm{gen}}(X)) \le \KL(q_\sigma\|q_\theta) + \mathrm{DecGap} \le \KL(\Ptrue^{[s_{\min}, s_{\max}]}\|\Ptheta^{[s_{\min}, s_{\max}]}) + \mathrm{DecGap}$, so minimizing the loss directly drives generated sequences toward $p(X)$.
    \item \emph{No collapse, no cryptography:} The optimum is shaped by the finite capacities of $(\mathcal{D}, \calF)$---restricting $\mathcal{D}$ excludes $E_\phi \equiv 0$, while restricting $\calF$ penalizes only high-frequency structure $f_\theta$ cannot denoise, leaving smooth, learnable non-Gaussian structure unpenalized (Figure~\ref{fig:kl_static_vs_path}b).
    \item \emph{Canonical regime $s_{\min} > 0$ (variational power control / Reverse Waterfilling):} In classical rate--distortion theory~\cite{shannon1948mathematical,cover2006elements}, the Gaussian channel power budget is an \emph{inequality} $\E[\|E\|^2] \le P$ rather than an equality. Under~\eqref{eq:anti_enc} with $s_{\min}>0$, the additive penalty $\frac{\alpha_{\min}^2}{2}\|E_\phi\|_2^2$ lets the encoder adapt its signal power variationally to task entropy---collapsing low-entropy filler coordinates toward zero while allocating power to informative branching tokens---with zero mean, full rank on active directions, and no normalization layers, \mbox{\texttt{running\_mean}}/\mbox{\texttt{running\_rms}} buffers, EMA-to-BN lag, or forward \texttt{all\_reduce} (at $s_{\min}=0.05$, $\alpha_{\min}^2 \approx 0.049$).
    \item \emph{Limiting regime $s_{\min} = 0$:} Identity~\eqref{eq:anti_enc} holds verbatim for any $\E[\|E_\phi\|_2^2] < \infty$ since $\calL_{\mathrm{prior}}^{(0)} \equiv 0$. However, without a scale penalty at $s_{\min}=0$, optimization can push $\|E_\phi\| \to \infty$ and hide all signal inside a narrow spike as $s \to 0^+$; accordingly, our earlier OpenWebText pretraining run enforced the hard unit-power constraint $\E[\|E_\phi\|_2^2] = D$.
\end{enumerate}

\subsection{Block-Causal Factorization and Beyond-Text Extensions}
\label{sec:theory_factorizations}

Theorem~\ref{thm:elbo} is agnostic to how the channel and predictor factorize dependencies. Throughout, let $D = K d_{\mathrm{lat}}$ denote the total sequence latent dimension ($K = L/p$ latent vectors of width $d_{\mathrm{lat}}$; for patch-free $p=1$, $K=L$ and $D = L d_{\mathrm{lat}}$). Partitioning a length-$L$ sequence into $M = L/B$ blocks of size $B$ defines a \textbf{single spectrum of factorizations}: $B=1$ yields token-by-token \emph{Continuous-State AR}, $1 < B < L$ yields \emph{Block-Causal Latent Diffusion}, and $B=L$ recovers full \emph{Bidirectional Diffusion}.

\begin{proposition}[Block-Causal Chain-Rule ELBO and Kailath Context Filtering]
\label{prop:causal_elbo}
Partition $X = (X^{(1)},\dots,X^{(M)})$ into $M$ blocks of size $B$, let $E^{(m)} = E_{\phi,m}(X^{(\le m)}) \in \R^{(B/p)\,d_{\mathrm{lat}}}$ be block-causal latent embeddings (dimension $B d_{\mathrm{lat}}$ when $p=1$) with independent AWGN outputs $Z_\sigma^{(m)} = \alpha E^{(m)} + \sigma\eta^{(m)}$ ($m=1,\dots,M$), and let $c_{m-1} = g(Z_\sigma^{(<m)})$ be any strictly block-causal measurable summary of past noisy observations. Defining the conditional per-block loss
\begin{equation}
\label{eq:causal_elbo}
    \calL_{\mathrm{diff}}^{\mathrm{BC}}(\phi, \theta)
    \coloneqq \sum_{m=1}^M \frac{s_{\max}}{2}\,\E_{s \sim \mathrm{Unif}[0,s_{\max}]}\!\left[\big\|r^{(m)}_s - f_\theta(Z^{(m)}_s, s, c_{m-1})\big\|_2^2\right],
\end{equation}
(or its $s_{\min}$-prior counterpart on $[s_{\min}, s_{\max}]$ plus $\sum_m \calL_{\mathrm{prior}}^{(s_{\min})}(E^{(m)})$), we obtain the exact block-causal ELBO
\[
    \calL_{\mathrm{CE}}^{\mathrm{seq}}(\phi,\psi) + \calL_{\mathrm{diff}}^{\mathrm{BC}}(\phi,\theta)
    = H(X) + \KL(\Ptrue^{\mathrm{BC}} \,\|\, \Ptheta^{\mathrm{BC}}) + \Delta_{\mathrm{ctx}}
      + \mathrm{DecGap}(\phi,\psi),
\]
where $\Delta_{\mathrm{ctx}} \coloneqq \sum_{m=1}^M I(Z_\sigma^{(m)}; Z_\sigma^{(<m)} \mid c_{m-1}) \ge 0$ vanishes whenever $c_{m-1}$ is a sufficient causal summary of $Z_\sigma^{(<m)}$.
\end{proposition}
\noindent\emph{Proof sketch.} Conditioning Theorem~\ref{thm:elbo} on $c_{m-1}$ and applying the chain rule of mutual information across blocks recovers $I(X; Z_\sigma) + \Delta_{\mathrm{ctx}}$ because $\eta^{(m)}$ is independent of the past (proof for $B=1$ and general $B$ in \hyperref[app:proof_prop3]{Appendix~\ref{app:proof_prop3}}).

\paragraph{Soft-Embedding Kailath Context.}
Because Proposition~\ref{prop:causal_elbo} holds for \emph{any} measurable filter $c_{m-1} = g(Z_\sigma^{(<m)})$, a particularly clean choice for block-causal diffusion ($B \ge 1$) reuses the decoder's already-computed token probabilities directly in the embedding basis:
\begin{equation}
\label{eq:soft_emb_ctx}
    c_{m-1}^{\mathrm{soft}} \coloneqq \sum_{v=1}^{V} D_\psi\big(v \mid Z_\sigma^{(<m)}\big)\,\mathrm{Emb}(v).
\end{equation}
This \texttt{soft\_emb} filter offers three advantages at zero extra parameter cost: (i)~\emph{shared basis with the prompt}, since discrete prompt tokens $\mathrm{Emb}(x_j)$ and predicted soft embeddings $c^{\mathrm{soft}}$ lie in the exact same vector space (avoiding the basis mismatch of feeding raw decoder hidden states $h^{\mathrm{dec}}$ into a prompt-conditioned DiT); (ii)~\emph{continuous uncertainty preservation}, keeping gradients smooth and multimodal ambiguity intact across block boundaries instead of committing prematurely via hard $\arg\max$; and (iii)~\emph{zero extra forward passes}, since $D_\psi(\cdot \mid Z_\sigma^{(<m)})$ is already evaluated by $\calL_{\mathrm{CE}}^{\mathrm{seq}}$.

\paragraph{Extensions to Multiple Modalities and Natural Images.}
\label{sec:omni_math}\label{sec:image_wf_math}
The same exact I-MMSE / Kailath--Girsanov cancellation extends directly beyond single-sequence text in two ways (proof sketches in \hyperref[app:proof_omni]{Appendix~\ref{app:proof_omni}}--\hyperref[app:proof_nested]{\ref{app:proof_nested}}): (i)~for $M$ modalities $(X^{(1)},\dots,X^{(M)})$ with independent log-SNR coordinates $\mathbf{s}=(s_1,\dots,s_M)$, the multivariate I-MMSE gradient $\nabla_{\mathbf{s}} I(X;\mathbf{Z}_{\mathbf{s}})$ is conservative, so integrating along \emph{any} monotone path $\gamma$ from $\mathbf{0}$ to $\mathbf{s}_{\max}$ yields a path-independent joint ELBO supporting Joint, T2I, and I2T generation inside one model; and (ii)~for natural images with strong local pixel correlations, applying the identity \emph{recursively} to the conditional pixel distribution $p(X\mid Z_{\sigma_z})$ yields a nested two-level ELBO with a strictly local conditional I-MMSE decoder (Remark~\ref{rem:locality}: finite receptive field prevents bypassing $Z_{\sigma_z}$).

\begin{remark}[Locality Principle for Conditional Image Decoders]
\label{rem:locality}
When the discrete decoder is replaced by a nested conditional I-MMSE diffusion decoder $g_\psi(Y_{s_y}, s_y \mid Z_{\sigma_z})$ for natural photography, restricting $g_\psi$ to a strictly finite receptive field prevents it from modeling global layout directly from $Y_{s_y}$ and ensures all long-range structure flows through $Z_{\sigma_z}$.
\end{remark}

\section{Architectural Instantiations: The Design Space of LLD}
\label{sec:arch}

Section~\ref{sec:theory} specifies a single variational objective and its causal and multimodal extensions, leaving the choice of encoder $E_\phi$, predictor $f_\theta$, and decoder $D_\psi$ open. In practice, every model in this report is a concrete instantiation of the same triple $(E_\phi, f_\theta, D_\psi)$ tailored to the data geometry:
\begin{enumerate}
    \item \textbf{Block-Parallel \& Bidirectional Diffusion (Section~\ref{sec:arch_diff}):} instantiates Theorem~\ref{thm:elbo} with a bidirectional or block-causal Diffusion Transformer, to which standard few-step continuous distillation (e.g.\ reverse-KL / DMD2) applies directly.
    \item \textbf{Continuous-State Autoregressive Modeling (Section~\ref{sec:arch_ar}):} instantiates Proposition~\ref{prop:causal_elbo} at $B=1$ with Kailath-filtered decoder context $h^{\mathrm{dec}}_{<t}$ and a per-token I-MMSE MLP, eliminating the discrete softmax bottleneck.
    \item \textbf{Multimodal \& Image Extensions (Section~\ref{sec:image_wf}):} applies the same exact objective to joint text--image modeling and natural photography.
\end{enumerate}

\subsection{Block-Parallel and Bidirectional Latent Diffusion}
\label{sec:arch_diff}

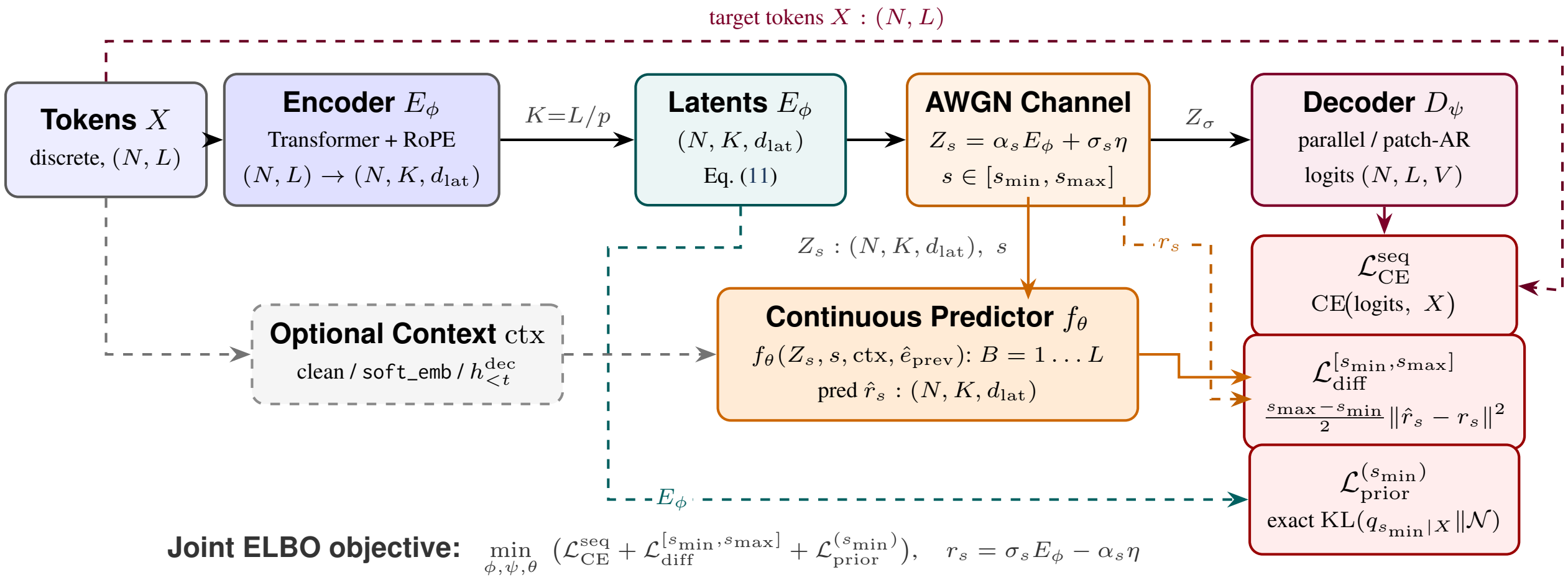
\begin{figure}[t]
\centering
\resizebox{\textwidth}{!}{%
\begin{tikzpicture}[
    >=Stealth,
    font=\small,
    box/.style={draw=black!65, rounded corners=4pt, thick, align=center, inner sep=5.5pt, minimum height=1.25cm},
    lbl/.style={font=\scriptsize, text=black!75, align=center}
]
\node[box, fill=blue!7, minimum width=2.2cm] (inp) at (0,0) {\textbf{Tokens $X$}\\{\scriptsize discrete, $(N, L)$}};
\node[box, fill=blue!12, minimum width=2.4cm] (enc) at (2.8,0) {\textbf{Encoder $E_\phi$}\\{\scriptsize Transformer + RoPE}\\{\scriptsize $(N,L) \to (N,K,d_{\mathrm{lat}})$}};
\node[box, fill=teal!8, draw=teal!65!black, minimum width=2.3cm] (norm) at (6.95,0) {\textbf{Latents $E_\phi$}\\{\scriptsize $(N,K,d_{\mathrm{lat}})$}\\{\scriptsize Eq.~\eqref{eq:anti_enc}}};
\node[box, fill=orange!10, draw=orange!75!black, minimum width=2.6cm] (awgn) at (10.1,0) {\textbf{AWGN Channel}\\{\scriptsize $Z_s = \alpha_s E_\phi + \sigma_s \eta$}\\{\scriptsize $s \in [s_{\min}, s_{\max}]$}};
\node[box, fill=purple!8, draw=purple!65!black, minimum width=2.9cm] (dec) at (14.0,0) {\textbf{Decoder $D_\psi$}\\{\scriptsize parallel / patch-AR}\\{\scriptsize logits $(N,L,V)$}};

\node[box, fill=black!4, draw=black!45, dashed, minimum width=2.8cm, minimum height=0.9cm] (ctx) at (3.3,-2.35) {\textbf{Optional Context $\mathrm{ctx}$}\\{\scriptsize clean / \texttt{soft\_emb} / $h^{\mathrm{dec}}_{<t}$}};
\node[box, fill=orange!16, draw=orange!80!black, minimum width=4.6cm, minimum height=1.20cm] (dit) at (9.0,-2.35) {\textbf{Continuous Predictor $f_\theta$}\\{\scriptsize $f_\theta(Z_s, s, \mathrm{ctx}, \hat e_{\mathrm{prev}})$: $B=1\dots L$}\\{\scriptsize pred $\hat r_s: (N,K,d_{\mathrm{lat}})$}};

\node[box, fill=red!7, draw=red!60!black, minimum width=2.9cm, minimum height=0.82cm] (lce) at (14.0,-1.60) {\textbf{$\calL_{\mathrm{CE}}^{\mathrm{seq}}$}\\{\scriptsize $\mathrm{CE}\!\big(\text{logits},\; X\big)$}};
\node[box, fill=red!7, draw=red!60!black, minimum width=2.9cm, minimum height=1.06cm] (ldiff) at (14.0,-2.76) {\textbf{$\calL_{\mathrm{diff}}^{[s_{\min},s_{\max}]}$}\\[2pt]{\scriptsize $\frac{s_{\max}-s_{\min}}{2}\|\hat r_s - r_s\|^2$}};
\node[box, fill=red!7, draw=red!60!black, minimum width=2.9cm, minimum height=0.82cm] (lprior) at (14.0,-3.94) {\textbf{$\calL_{\mathrm{prior}}^{(s_{\min})}$}\\{\scriptsize exact $\KL(q_{s_{\min}|X}\|\N)$}};

\draw[->, thick] (inp) -- (enc);
\draw[->, thick] (enc) -- node[above, lbl] {$K{=}L/p$} (norm);
\draw[->, thick] (norm) -- (awgn);
\draw[->, thick] (awgn) -- node[above, lbl] {$Z_\sigma$} (dec);
\draw[->, thick, orange!80!black] (10.1,-0.625) -- (10.1,-1.75);
\node[left, lbl] at (10.0,-1.18) {$Z_s:(N,K,d_{\mathrm{lat}}),\;s$};
\draw[->, thick, dashed, black!55] (inp.south) |- (ctx.west);
\draw[->, thick, dashed, black!55] (ctx) -- (dit);

\draw[->, thick, purple!65!black] (dec.south) -- (lce.north);
\draw[->, thick, dashed, purple!55!black] (inp.north) -- (0,1.08) -- (15.95,1.08) -- (15.95,-1.65) -- (lce.east);
\node[above, lbl, text=purple!65!black] at (7.9,1.08) {target tokens $X: (N,L)$};

\draw[->, thick, orange!80!black] (dit.east) -- (11.75,-2.35) |- (12.55,-2.60);
\draw[->, thick, dashed, orange!75!black] (11.15,-0.625) -- (11.15,-1.15) -- (12.10,-1.15) -- (12.10,-2.84) -- (12.55,-2.84);
\node[lbl, text=orange!75!black, fill=white, inner sep=1pt] at (11.65,-1.15) {$r_s$};
\draw[->, thick, dashed, teal!75!black] (norm.south) -- (6.95,-1.18) -- (5.5,-1.18) -- (5.5,-3.94) -- (lprior.west);
\node[lbl, text=teal!75!black, fill=white, inner sep=1pt] at (6.2,-3.94) {$E_\phi$};

\node[lbl, text=black!80] at (6.0,-4.55) {\textbf{Joint ELBO objective:}\quad $\displaystyle \min_{\phi,\psi,\theta}\;\big(\calL_{\mathrm{CE}}^{\mathrm{seq}} + \calL_{\mathrm{diff}}^{[s_{\min}, s_{\max}]} + \calL_{\mathrm{prior}}^{(s_{\min})}\big)$, \quad $r_s = \sigma_s E_\phi - \alpha_s \eta$};
\end{tikzpicture}%
}
\caption{\textbf{Conceptual Laminar Latent Diffusion architecture.} An encoder maps discrete tokens into continuous latents (optionally merging $p$ tokens per vector) governed by~\eqref{eq:anti_enc}; any continuous velocity predictor $f_\theta$ (spanning block sizes $B=1$ to $B=L$, with optional context and Tweedie self-conditioning $\hat e_{\mathrm{prev}}$) denoises $Z_s$ on $[s_{\min}, s_{\max}]$; and a decoder with tractable log-likelihood reconstructs tokens from $Z_\sigma$. All components train jointly end-to-end on $\calL_{\mathrm{CE}}^{\mathrm{seq}} + \calL_{\mathrm{diff}}^{[s_{\min}, s_{\max}]} + \calL_{\mathrm{prior}}^{(s_{\min})}$ (specific benchmark configurations are listed in Table~\ref{tab:configs}).}
\label{fig:owt_arch}
\end{figure}

\paragraph{Non-Singular Angular PF-ODE.}
Figure~\ref{fig:owt_arch} summarizes the conceptual architecture shared across block sizes. Setting $\cos\varphi = \sigma_s = e^{-s/2}$ and $\sin\varphi = \alpha_s = \sqrt{1-e^{-s}}$ maps log-SNR $s \in [s_{\min}, s_{\max}]$ to the finite angle $\varphi \in [\varphi_{\min}, \varphi_{\max}]$ ($\varphi_{\min} = \arccos(e^{-s_{\min}/2})$, $\varphi_{\max} = \arccos\sigma$), with $Z(\varphi) = \sin\varphi\,E_\phi(X) + \cos\varphi\,\eta$. Differentiating the probability flow ODE~\cite{song2021score} with respect to $\varphi$ removes all coordinate singularities at $s=0$ and $s \to \infty$:
\begin{equation}
    \frac{dZ}{d\varphi} = v^*(Z_\varphi, \varphi) \coloneqq \E[r_s \mid Z_\varphi] \approx f_\theta\big(Z_\varphi, -2\ln\cos\varphi\big), \qquad \varphi \in [\varphi_{\min}, \varphi_{\max}].
\end{equation}
Although~\eqref{eq:anti_enc} does not explicitly add a curvature penalty, sharp transitions along $\varphi$ are directly penalized inside the path-space divergence $\KL(\Ptrue^{[s_{\min}, s_{\max}]}(\phi)\,\|\,\Ptheta^{[s_{\min}, s_{\max}]})$ for any denoiser class of bounded temporal variation. For general signal power $P = \E[\|E_\phi\|_2^2] < \infty$, write the RMS velocity
\[
    V(\varphi) \coloneqq \big(\E[\|v^*(Z_\varphi,\varphi)\|_2^2]\big)^{1/2}
    = \sqrt{\cos^2\varphi\,P + \sin^2\varphi\,D - \mathrm{mmse}_r(\varphi)}
\]
(which reduces to $\sqrt{D - \mathrm{mmse}_r(\varphi)}$ at unit power $P=D$). Minkowski's integral inequality along the exact PF-ODE trajectory gives $\kappa(\varphi) \coloneqq (\E[\|d^2 Z/d\varphi^2\|_2^2])^{1/2} \ge |dV/d\varphi|$ pointwise, and hence $\frac{1}{D}\int_{\varphi_1}^{\varphi_2} \kappa^2\,d\varphi \ge \frac{(V(\varphi_2)-V(\varphi_1))^2}{D(\varphi_2-\varphi_1)}$ (which diverges as $\Omega(\sqrt{D})$ across a Soft-Covering cliff of width $\Delta\varphi = O(D^{-1/2})$). More quantitatively, for any denoiser class $\calF_m$ satisfying $\|f_\theta(Z(\varphi'),\varphi') - f_\theta(Z(\varphi),\varphi)\|_{L^2} \le \sqrt{D}\,m\,|\varphi'-\varphi|$, a jump of height $J$ in the normalized RMS velocity $V(\varphi)/\sqrt{D}$ across $[\varphi_0-\delta, \varphi_0+\delta]$ ($\delta < \frac{J}{2m} \le \min(\varphi_0 - \varphi_{\min},\, \varphi_{\max}-\varphi_0)$) incurs the exact path-KL lower bound
\[
    \frac{1}{D}\,\KL(\Ptrue^{[s_{\min}, s_{\max}]}(\phi)\,\|\,\Ptheta^{[s_{\min}, s_{\max}]})
    \ge \tan\!\Big(\varphi_0 - \frac{J}{2m}\Big)\,\frac{(J - 2m\delta)_+^3}{12\,m},
\]
simultaneously penalizing late ($\tan\varphi_0$) and sharp ($(J-2m\delta)_+^3$) transitions. Sampling $\varphi \sim \mathrm{Unif}[\varphi_{\min},\varphi_{\max}]$ ($ds/d\varphi = 2\tan\varphi$, density $p_{\mathrm{ang}}(s) = (2(\varphi_{\max}-\varphi_{\min})\sqrt{e^s-1})^{-1}$) aligns training samples with the uniform $\varphi$-grid of the Heun solver and strictly lowers Monte Carlo variance relative to $s \sim \mathrm{Unif}[s_{\min},s_{\max}]$ if and only if $\frac{2(\varphi_{\max}-\varphi_{\min})}{s_{\max}-s_{\min}}\int_{s_{\min}}^{s_{\max}} h(s)\sqrt{e^s-1}\,ds < \int_{s_{\min}}^{s_{\max}} h(s)\,ds$ ($h(s)=\E_{X,\eta}[\|r_s-f_\theta\|_2^4]$), which holds for small $\sigma \lesssim 0.25$ (text/image DiT), whereas moderate $\sigma \approx 0.5$ (AR) uses uniform or stratified $s$.

\paragraph{Optional Patch-Merge Bottleneck and Block-Causal Conditioning.}
In the simplest configuration, each token maps to its own latent vector ($p=1$, $K=L$). Optionally, to shorten the Diffusion Transformer (DiT)~\cite{peebles2023dit} sequence length by a factor of $p$ without losing local context, a Transformer encoder/decoder can group $p$ consecutive tokens into a single latent vector via a linear Patch-Merge bottleneck ($K=L/p$; in our web-scale text runs we use $p=4$, giving a $4\times$ shorter latent sequence):
\[
    (N, L, d_{\mathrm{model}}) \xrightarrow{\text{reshape}} (N, K, p\cdot d_{\mathrm{model}}) \xrightarrow{\text{Patch-MLP}} (N, K, d_{\mathrm{lat}}).
\]
A short single-pass gradient ramp $\lambda \in [0,1]$ on encoder gradients entering $\calL_{\mathrm{diff}}$ via $E_{\mathrm{diff}} = \lambda E + (1-\lambda)\,\mathrm{sg}(E)$ prevents early collapse before $D_\psi$ learns to decode; under~\eqref{eq:anti_enc}, this brief warmup lets $\calL_{\mathrm{CE}}^{\mathrm{seq}}$ open the channel before $\calL_{\mathrm{diff}}^{[s_{\min}, s_{\max}]} + \calL_{\mathrm{prior}}^{(s_{\min})}$ take over, requiring no normalization layers or running statistics (our earlier OpenWebText runs used the $s_{\min}=0$ limit with DDP-synchronized global centering and RMS normalization).

To support long sequences ($L=512+$) and arbitrary prompt continuation, we partition the sequence into variable-length blocks ($K_b \in [4, 32]$ patches, i.e., $16$--$128$ tokens) processed causally across blocks and bidirectionally within each block using a vectorized $2K$ staircase mask with shared 1D-RoPE positions and an exact $O(M)$ KV-cache. In our unified \textbf{LLD v2} block-causal architecture, the DiT and AE decoder condition block $m$ either on exact discrete past tokens $X^{(<m)}$ (\textbf{Clean-Token Context}, used for open-domain text) or on the differentiable \textbf{\texttt{soft\_emb} Kailath Context}~\eqref{eq:soft_emb_ctx} (which preserves continuous uncertainty and avoids discrete resets across block boundaries on multi-step reasoning tasks). To accelerate multi-step consistency within each block, we also support \textbf{Tweedie self-conditioning}~\cite{chen2023analogbits}: during training, with probability $p=0.5$, we pass a detached clean-latent estimate $\hat e_{\mathrm{prev}} = \alpha_s Z_s + \sigma_s f_\theta(Z_s, s)$ through a zero-initialized projection into $f_\theta$ (only $\sim 3\mathrm{k}$ extra parameters, preserving first-step calibration when $\hat e_{\mathrm{prev}}=0$); during Heun sampling, $\hat e_{\mathrm{prev}}$ is updated recurrently across steps. Both variants adopt \textbf{AdaLN-Single}~\cite{chen2024pixart} to share the timestep MLP across layers ($\sim 30\%$ parameter savings). To eliminate independent subword splicing across the $4$ tokens inside a patch, a lightweight ($1.8\mathrm{M}$) causal \texttt{IntraPatchAR} head refines slots $0 \to 1 \to 2 \to 3$ in parallel across all patches ($<0.3\mathrm{ms}$ overhead). For global constraint-satisfaction tasks without causal order (such as $9\times 9$ Sudoku), we drop the causal block mask and apply the same I-MMSE diffusion bidirectionally over all $81$ cells simultaneously (\texttt{diff\_immse}).

\begin{remark}[Scalar vs.\ Block-Causal SNR on Deterministic Chains]
When global bidirectional diffusion ($B=L$) uses a single scalar log-SNR $s_b$ across a long deterministic reasoning chain, correlated tokens leak information laterally to their neighbors for $s_b \gtrsim 0.02$, causing a sharp phase transition near $s \approx 0.02$ while leaving the initial step near $s_{\min}$ uninformative. Factorizing into causal blocks ($B=4$--$16$) or per-token noise schedules removes this lateral leakage and yields smooth denoising across the full $[s_{\min}, s_{\max}]$ interval.
\end{remark}

\paragraph{Sampling and Post-Training Distillation.}
\label{sec:arch_idlm}
After joint training finishes, sampling starts from pure Gaussian noise $Z_{\varphi_{\min}} \sim \N(0, I_D)$ and integrates the angular PF-ODE $dZ/d\varphi = f_\theta(Z_\varphi, -2\ln\cos\varphi)$ from $\varphi_{\min}$ to $\varphi_{\max} = \arccos\sigma$ using a $2$nd-order Heun solver, then decodes $X \sim D_\psi(\cdot \mid Z_\sigma)$ (for block-causal models, blocks are generated sequentially while caching clean past tokens). Because both the latent manifold $q_\sigma$ and the velocity predictor $f_\theta$ are strictly continuous, any standard continuous distillation method applies directly as a post-training step---in particular, reverse-KL distribution matching (DMD2~\cite{yin2024dmd2}) compresses multi-step Heun sampling down to just a few steps per block (e.g.\ $4$ steps for a $128$-token block, or $32$~tokens per forward pass).

\subsection{Continuous-State Autoregressive Modeling with Kailath Filtering}
\label{sec:arch_ar}

The exact same I-MMSE formalism also yields a strictly causal, patch-free ($p=1$) \textbf{Continuous-State AR} language model whose Transformer trunk operates entirely in continuous latent space without discrete tokens or softmax bottlenecks~\cite{yang2018breaking}. This \texttt{AR-IMMSE} architecture with $h^{\mathrm{dec}}_{<t}$ specializes Proposition~\ref{prop:causal_elbo} to $B=1$ (in Section~\ref{sec:exp} we evaluate it as a causal baseline on Sudoku, whereas step-by-step reasoning at $b=1$ uses the unified variable-block \textbf{LLD v2} with \texttt{soft\_emb}).

\paragraph{Patch-Free Causal Autoencoder ($p=1$).}
A causal $1\mathrm{D}$-RoPE encoder (\texttt{CausalLatentAE}) maps the prefix $X_{\le t} \mapsto E_t \in \R^{d_{\mathrm{lat}}}$ under the variational $s_{\min}$-prior~\eqref{eq:anti_enc} (or DDP-synchronized global RMS normalization in the $s_{\min}=0$ limit), enabling per-token Shannon water-filling and cross-token predictive coding, followed by AWGN $Z_{\sigma,t} = \alpha E_t + \sigma\eta_t$. Crucially, the causal decoder receives \emph{only} the continuous trajectory $Z_{\sigma,\le t}$ without any clean-token skip $X_{<t}$, ensuring posterior collapse remains impossible ($\sum_t H(X_t) \gg H(X)$ at $E \equiv 0$).

\paragraph{Kailath-Filtered Decoder Context ($h^{\mathrm{dec}}_{<t} \to \mathrm{Trunk}$).}
Feeding raw noisy channel outputs $Z_{\sigma,<t}$ directly into the causal AR trunk forces long-range memory to operate through $\sim 30$--$42\%$ additive channel variance ($\sigma \in [0.54, 0.65]$). By Proposition~\ref{prop:causal_elbo} and Kailath's innovations theorem~\cite{kailath1968innovations}, conditioning the AR trunk on any strictly causal function of $Z_{\sigma,<t}$ preserves the exact ELBO identically. Using the causal AE decoder's pre-head hidden states $h^{\mathrm{dec}}_{<t} = \mathrm{DecNorm}(\mathrm{DecBlocks}(Z_{\sigma,<t}))$ as the trunk input supplies a noise-filtered continuous memory while keeping the AR trunk $100\%$ free of discrete tokens and softmax bottlenecks, with zero train--inference mismatch.

\paragraph{Continuous AR Trunk and Stratified Per-Token I-MMSE MLP.}
A causal $1\mathrm{D}$-RoPE Transformer maps $[\texttt{BOS}_{\mathrm{ctx}}, h^{\mathrm{dec}}_{<t}] \mapsto h_{t-1}$ (accelerated via block-sparse \texttt{FlexAttention}~\cite{dong2024flexattention}, \texttt{ReLU}$^2$, untied zero-init heads, one-long-sequence packing, and batched \texttt{Muon}~\cite{jordan2024muon}), while a lightweight per-token AdaLN-SwiGLU MLP $f_\theta(Z_{t,s}, s, h_{t-1})$ (zero attention, trained with $M=4$ stratified SNR bins per pass) models the multimodal next-state distribution $p_\theta(Z_{\sigma,t} \mid h_{t-1})$ via~\eqref{eq:causal_elbo}. At inference, $2$--$4$ Heun steps with an adjustable initial noise scale $Z_{\varphi_{\min}} = \tau\eta$ ($\tau \in [0,1]$) unify deterministic mode-seeking reasoning ($\tau \to 0$) and full multimodal sampling ($\tau = 1$) inside a single model.

\section{Empirical Evaluation}
\label{sec:exp}

Table~\ref{tab:configs} summarizes the model configurations evaluated across four empirical blocks: web-scale block-parallel diffusion and zero-shot codec transfer on OpenWebText$\to$FineWeb and LM1B (Section~\ref{sec:exp_lm}); geometry of the learned web-scale manifold (Section~\ref{sec:owt_geometry}); reasoning, the JEPA Paradox, and global constraints (Section~\ref{sec:exp_reason}); and preliminary beyond-text experiments on \emph{Colored Shapes} and \emph{AFHQ-128} (Section~\ref{sec:image_wf}).

\begin{table}[h]
\centering
\small
\setlength{\tabcolsep}{4.5pt}
\caption{Overview of the experimental suite, ordered by guiding question (Q1--Q4). All models share the same parameter-free ELBO~\eqref{eq:intro_bridge} and differ only in how $(E_\phi, f_\theta, D_\psi)$ are instantiated for the task geometry.}
\label{tab:configs}
\resizebox{\textwidth}{!}{%
\begin{tabular}{@{}clllc@{}}
\toprule
Q & Instantiation & Corpus / Task & Channel ($p, d_{\mathrm{lat}}, \sigma$) & Params \\
\midrule
Q1 & Bidirectional LLD ($s_{\min}=0.05$) & LM1B ($L=128$, BERT-30k, $65.5\mathrm{B}$ tok) & $p=4,\; 32\mathrm{D},\; 0.25$ & $45.5\mathrm{M} + 93.0\mathrm{M}$ \\
Q1, Q2 & Block-Causal LLD + DMD & OpenWebText ($L=1024$, BPE-50k) $\to$ FineWeb 0-shot & $p=4,\; 32\mathrm{D},\; 0.25$ & $55\mathrm{M} + 103\mathrm{M}$ \\
\midrule
Q3 & Block-Causal LLD v2 (soft ctx, SC) & Official ProntoQA 5-hop \& Forking Mazes & $p=1,\; 8\mathrm{D},\; 0.55,\; s_{\min}{=}0.05$ & $14$--$23.5\mathrm{M}$ \\
Q3 & Bidirectional LLD (SC) & $9\times 9$ Sudoku \& Sudoku-Extreme ($81$ cells) & $p=1,\; 4\mathrm{D},\; 0.62,\; s_{\min}{=}0.05$ & $28.1\mathrm{M}$ \\
\midrule
Q4 & Symmetric Joint Omnimodal LLD & Colored Shapes ($32^2$, exact $H{=}13.07$ nats) & $22$ tokens, $\sigma{=}0.42$ & $21.4\mathrm{M}$ \\
Q4 & Nested LocalConv LLD & AFHQ-128 ($128^2$, preliminary) & $K=64,\; 32\mathrm{D},\; 0.30$ & $50.6\mathrm{M}$ \\
\bottomrule
\end{tabular}%
}
\end{table}

\subsection{Web-Scale Language Modeling and Zero-Shot Codec Transfer}
\label{sec:exp_lm}

\paragraph{LM1B matched-budget few-step benchmark (Theorem~\ref{thm:elbo}, $s_{\min}=0.05$).}
We first evaluate a fully bidirectional LLD model ($L=128$, \texttt{bert-base-uncased} $V=30{,}522$, $\text{AE}=45.48\mathrm{M}$, $\text{DiT}=92.99\mathrm{M}$, total $138.47\mathrm{M}$ matching active parameters of MDLM/VADD~\cite{xie2026vadd}/E-MoE~\cite{ivanov2026emoe}; note that one denoising pass of $\text{DiT}+\text{AE}_{\mathrm{dec}}$ touches ${\sim}116\mathrm{M}$ parameters) trained cleanly from scratch for $500\mathrm{k}$ steps $\times N_{\mathrm{global}}=1024$ ($65.54\mathrm{B}$ tokens, matching the $1\mathrm{M}\times 512=65.5\mathrm{B}$ budget of the baselines) under the exact ELBO~\eqref{eq:anti_enc} from step~0 ($\lambda=1$, zero BatchNorm, $s_{\min}=0.05$, $p=4$, $d_{\mathrm{lat}}=32$, $\sigma=0.25$). Latent power self-regulates smoothly from $\mathrm{pow}_{q50}=0.19$ ($10\mathrm{k}$) to $0.68$ ($500\mathrm{k}$, $q90=1.11$) as validation ELBO drops from $4.541$ to $3.804$ ($470\mathrm{k}$) / $3.866$ ($500\mathrm{k}$, $\mathrm{CE}=2.00$, $\mathrm{rec}=59.8\%$). Under the LM1B protocol of \citet{ivanov2026emoe} ($2{,}000$ unconditional samples, \texttt{gpt2-large} Gen-PPL, mean per-sequence unigram entropy $H_{\mathrm{seq}}$, and \textbf{exact} DiT NFE counting where the Tweedie readout is counted as $1$ evaluation; Table~\ref{tab:lm1b_nfe}), LLD achieves $\mathrm{GenPPL}=83.11$ ($H_{\mathrm{seq}}=4.134$, $\mathrm{Dist\text{-}4}=0.919$, $\mathrm{Rep\text{-}4}=0.118$) with \texttt{dtemp=0.0} and beats every baseline even under stochastic decoding (\texttt{dtemp=0.5}: $114.81$, $H_{\mathrm{seq}}=4.222$, $\mathrm{Dist\text{-}4}=0.953$, $\mathrm{Rep\text{-}4}=0.070$). Pure categorical decoding (\texttt{dtemp=1.0}) matches the data entropy exactly ($H_{\mathrm{seq}}=4.316$ vs.\ $4.32$, $\mathrm{Dist\text{-}4}=0.976$, $\mathrm{Rep\text{-}4}=0.035$) but incurs $\mathrm{GenPPL}=279.07$ due to the residual ${\approx}2.0\text{-nat}$ decoder token entropy. A full 2D sweep over $\tau\in[0.85,1.0]$ and $\mathrm{dtemp}\in[0,1]$ confirms that the exact Gaussian prior ($\tau=1.0$) strictly dominates the $(\mathrm{GenPPL}, H_{\mathrm{seq}})$ Pareto frontier.

\begin{table}[ht!]
\centering
\small
\setlength{\tabcolsep}{3.4pt}
\caption{\textbf{LM1B matched-budget ($65.5\mathrm{B}$-token) few-step benchmark} ($L=128$, \texttt{bert-base-uncased} $V=30{,}522$, $2{,}000$ samples, \texttt{gpt2-large} Gen-PPL, mean per-sequence unigram entropy $H_{\mathrm{seq}}$; data ref.\ $4.32$ in \citet{ivanov2026emoe} / $4.344$ on our val split). All models use $65\mathrm{B}$ training tokens and \textbf{exact} NFE counting ($1$ Euler step without readout for $\mathrm{NFE}=1$; $\mathrm{NFE}-1$ Euler steps $+ 1$ Tweedie readout for $\mathrm{NFE}\ge 2$). $\tau=1.0$ throughout; we report \texttt{dtemp=0.0} (argmax), \texttt{dtemp=0.5} (stochastic), and \texttt{dtemp=1.0} (categorical) honestly side by side.}
\label{tab:lm1b_nfe}
\resizebox{\textwidth}{!}{%
\begin{tabular}{@{}ccccccccccccccc@{}}
\toprule
& \multicolumn{2}{c}{MDLM ($65\mathrm{B}$)} & \multicolumn{2}{c}{SEDD ($65\mathrm{B}$)} & \multicolumn{2}{c}{VADD ($65\mathrm{B}$)} & \multicolumn{2}{c}{E-MoE ($65\mathrm{B}$)} & \multicolumn{2}{c}{\textbf{LLD (\texttt{dtemp=0.0})}} & \multicolumn{2}{c}{\textbf{LLD (\texttt{dtemp=0.5})}} & \multicolumn{2}{c}{LLD (\texttt{dtemp=1.0})} \\
\cmidrule(lr){2-3}\cmidrule(lr){4-5}\cmidrule(lr){6-7}\cmidrule(lr){8-9}\cmidrule(lr){10-11}\cmidrule(lr){12-13}\cmidrule(lr){14-15}
NFE & PPL $\downarrow$ & $H_{\mathrm{seq}}$ & PPL $\downarrow$ & $H_{\mathrm{seq}}$ & PPL $\downarrow$ & $H_{\mathrm{seq}}$ & PPL $\downarrow$ & $H_{\mathrm{seq}}$ & PPL $\downarrow$ & $H_{\mathrm{seq}}$ & PPL $\downarrow$ & $H_{\mathrm{seq}}$ & PPL $\downarrow$ & $H_{\mathrm{seq}}$ \\
\midrule
1   & 1433.8 & 4.37 & 1578.8 & 4.37 & 1270.8 & 4.34 & 643.8 & 4.35 & \textbf{335.85} & 4.036 & \textbf{458.23} & 4.163 & 1143.01 & 4.391 \\
2   &  997.5 & 4.37 & 1059.3 & 4.37 &  763.2 & 4.33 & 383.7 & 4.35 & \textbf{238.48} & 4.092 & \textbf{335.43} & 4.208 & 870.65 & 4.371 \\
4   &  477.8 & 4.36 &  456.0 & 4.34 &  370.5 & 4.33 & 235.4 & 4.34 & \textbf{131.88} & 4.177 & \textbf{185.30} & 4.269 & 483.61 & 4.380 \\
8   &  260.5 & 4.35 &  243.4 & 4.33 &  220.7 & 4.33 & 174.9 & 4.34 & \textbf{101.65} & 4.165 & \textbf{141.25} & 4.250 & 356.04 & 4.349 \\
16  &  179.4 & 4.35 &  166.7 & 4.33 &  168.4 & 4.33 & 146.4 & 4.34 & \textbf{90.93} & 4.152 & \textbf{126.65} & 4.237 & 310.01 & 4.331 \\
32  &  148.6 & 4.35 &  136.1 & 4.33 &  139.6 & 4.32 & 135.1 & 4.34 & \textbf{86.96} & 4.143 & \textbf{119.71} & 4.228 & 291.17 & 4.322 \\
64  &  134.1 & 4.35 &  125.6 & 4.32 &  127.4 & 4.32 & 128.1 & 4.33 & \textbf{84.29} & 4.137 & \textbf{116.17} & 4.225 & 282.79 & 4.317 \\
128 &  126.3 & 4.35 &  118.5 & 4.32 &  118.4 & 4.32 & 126.3 & 4.34 & \textbf{83.11} & 4.134 & \textbf{114.81} & 4.222 & 279.07 & 4.316 \\
\bottomrule
\end{tabular}%
}
\vspace{2pt}
{\scriptsize AR baseline in \citet{ivanov2026emoe}: Gen-PPL $=67.97$, $H_{\mathrm{seq}}=4.32$ at $\mathrm{NFE}=128$.}
\end{table}

\paragraph{OpenWebText scaling, distillation, and zero-shot codec transfer.}
On OpenWebText ($500\mathrm{k}$ steps, $59\mathrm{h}\,40\mathrm{m}$, $2.45\mathrm{M}\,\text{tok/s}$), joint training without AE freezing steadily lowers validation ELBO from $4.255$ ($5\mathrm{k}$) to $3.420$ ($495\mathrm{k}$; final $500\mathrm{k}$: $3.490$), drops reconstruction CE from $1.997$ to $1.209$ ($\mathrm{rec}=72.9\%$), and raises effective latent rank from $r_{\mathrm{eff}}=18.05/32$ (at $15.73\mathrm{B}$ tokens) to $22.22/32$ on validation ($69\%$, $\mathrm{pow}_{q10/50/90}=0.62/0.95/1.48$). Relative to $15.73\mathrm{B}$ tokens, $\tau=1.0$ DMD-4 ($32$ NFE) improves from $\mathrm{GenPPL}=48.33$ ($H=6.73$) to $40.93$ ($H=6.82$) and removes $\tau=0.85$ repetition collapse ($\mathrm{Rep\text{-}4}: 0.459 \to 0.081$; Table~\ref{tab:owt_lld}). Freezing the resulting $524.3\mathrm{B}$-token OWT autoencoder transfers zero-shot to \textbf{FineWeb}~\cite{penedo2024fineweb} ($6\mathrm{B}$ tokens), retaining $\mathrm{rec}=67.35\%$ and $\mathrm{pow}_{q10/50/90}=0.61/0.93/1.36$ while training a fresh DiT from scratch at $5.04\mathrm{M}\,\text{tok/s}$ ($2.06\times$ faster, $41.8\,\mathrm{GiB}$/GPU) to $\mathrm{GenPPL}=84.31$ ($H=6.99$, $\mathrm{Rep\text{-}4}=0.0094$) at $\tau=1.0$ and $32.87$ ($H=6.82$) at $\tau=0.85$ in $21.4~\mathrm{min}$.

\begin{table}[ht!]
\centering
\footnotesize
\setlength{\tabcolsep}{4.0pt}
\caption{\textbf{Main OpenWebText benchmark} ($L=1024$, GPT-2 BPE $V=50{,}257$, $\text{AE}=55.04\mathrm{M}$, $\text{DiT}=102.60\mathrm{M}$, $p=4$, $d_{\mathrm{lat}}=32$, $\sigma=0.25$, trained jointly for $500\mathrm{k}$ steps / $524.3\mathrm{B}$ tokens at $N_{\mathrm{global}}=1024$ on $8\times\mathrm{H200}$ without AE freezing). Throughput is steady-state on $1\times\mathrm{H200}$ (\texttt{bf16}, static KV-cache, \texttt{torch.compile(reduce-overhead)}). \textbf{LLD-DMD} outperforms the $512$-NFE teacher and discrete baselines at $32$--$64$ NFE while preserving high lexical entropy ($H\approx 6.75$--$7.00$), achieving $25.1\times$ higher throughput than Discrete AR ($N=16$) and $5.68\times$ higher than full-$1024$ IDLM ($32$ NFE, $N=16$).}
\label{tab:owt_lld}
\resizebox{\textwidth}{!}{%
\begin{tabular}{@{}lccccccc@{}}
\toprule
Model & NFE & Setting & GenPPL ($\downarrow$) & $H$ & Dist-4 & Rep-4 ($\downarrow$) & Throughput ($N{=}1$ / $N{=}16$) \\
\midrule
\textbf{LLD-DMD-4 (12k), blk=128} & \textbf{32} & $\tau=0.85$ & \textbf{32.63} & \textbf{6.85} & \textbf{0.880} & \textbf{0.081} & \textbf{22.9k / 235.5k tok/s} \\
\textbf{LLD-DMD-4 (12k), blk=64} & \textbf{64} & $\tau=0.80$ & \textbf{26.17} & \textbf{6.75} & \textbf{0.846} & \textbf{0.108} & \textbf{11.5k / 119.6k tok/s} \\
\textbf{LLD-DMD-8 (4k), blk=128} & \textbf{64} & $\tau=0.90$ & \textbf{30.17} & \textbf{7.00} & \textbf{0.832} & \textbf{0.119} & \textbf{14.1k / 134.4k tok/s} \\
\textbf{LLD-DMD-8 (4k), blk=64} & \textbf{128} & $\tau=1.00$ & \textbf{33.05} & \textbf{6.96} & \textbf{0.872} & \textbf{0.093} & \textbf{7.1k / 74.6k tok/s} \\
LLD-DMD-4 (12k), blk=128 & 32 & $\tau=1.00$ & 40.93 & 6.82 & 0.906 & 0.047 & 22.9k / 235.5k tok/s \\
LLD Teacher, blk=128 (32 Heun) & 256 & $\tau=0.85$ & 26.23 & 6.71 & 0.798 & 0.131 & --- \\
LLD Teacher, blk=128 (64 Heun) & 512 & $\tau=1.00$ & 48.47 & 6.89 & 0.935 & 0.028 & --- \\
\midrule
LLD-DMD-4 ($15.73\mathrm{B}$, blk=128) & 32 & $\tau=1.00$ & 48.33 & 6.73 & --- & --- & 22.9k / 235.5k tok/s \\
BD3-LM~\cite{arriola2025bd3lm} ($15.73\mathrm{B}$, blk=128)$^\dagger$ & 32 & rand., $p=0.9$ & 503.76 & 6.52 & 0.989 & --- & --- / 11.1k tok/s \\
BD3-LM~\cite{arriola2025bd3lm} ($15.73\mathrm{B}$, blk=128)$^\dagger$ & 512 & rand., $p=0.9$ & 62.78 & 6.64 & 0.950 & --- & --- / 0.74k tok/s \\
Discrete AR (throughput ref.) & 1024 & --- & --- & --- & --- & --- & 1.06k / 9.37k tok/s \\
\midrule
\emph{IDLM-MDLM (paper, full-1024)}$^\ddagger$ & \emph{32} & --- & \emph{20.37} & \emph{5.23} & --- & --- & \emph{22.9k / 41.5k tok/s} \\
\emph{IDLM-DCD g (paper, full-1024)}$^\ddagger$ & \emph{32} & --- & \emph{38.57} & \emph{5.35} & --- & --- & \emph{22.9k / 41.5k tok/s} \\
\bottomrule
\end{tabular}%
}
\vspace{2pt}
{\scriptsize $^\dagger$Confidence unmasking on BD3-LM collapses into repetition loops ($\mathrm{GenPPL}=5.21$, $H=2.26$, $\mathrm{Rep\text{-}4}=0.76$). $^\ddagger$Quality reported in \citet{li2026idlm}; throughput measured for a matched full-$1024$ DLM on the same $1\times\mathrm{H200}$.}
\end{table}

\FloatBarrier
\subsection{Geometry of the Learned Manifold}
\label{sec:owt_geometry}

The OpenWebText autoencoder ($524.3\mathrm{B}$ tokens) compresses each $4$-token patch into a single $32$-dimensional continuous vector ($8$ real coordinates per token) at channel noise $\sigma = 0.25$. To understand whether this learned representation is genuinely smooth, meaningful, and reusable---rather than a brittle, high-frequency code---we run five straightforward geometric tests on the frozen encoder and its $102.6\mathrm{M}$-parameter DiT predictor (Figure~\ref{fig:owt_32d}):

\begin{figure}[t]
\centering
\includegraphics[width=\textwidth]{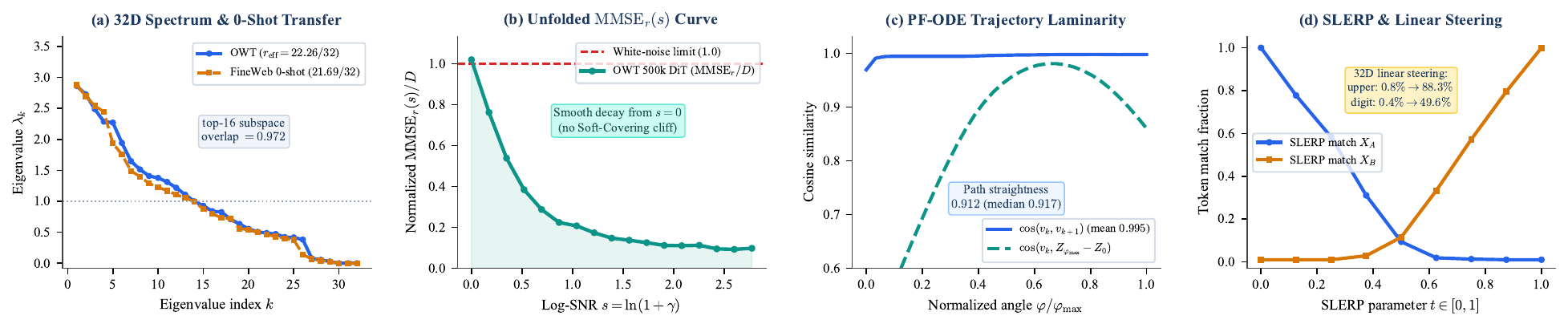}
\caption{\textbf{Geometry of the learned OpenWebText ($524.3\mathrm{B}$-token) latent manifold} ($32$ coordinates per $4$-token patch, i.e.\ $8$ per token). \textbf{(a)}~Variance along each principal axis on OWT ($r_{\mathrm{eff}}=22.26/32$) and unseen FineWeb ($21.69/32$); the top-$16$ subspace overlaps by $\mathbf{0.972}$. \textbf{(b)}~Denoising error $\mathrm{MMSE}_r(s)/D$ decays smoothly from $s=0$ with no Soft-Covering cliff. \textbf{(c)}~Trajectory laminarity over $32$ Heun steps: straightness $\mathbf{0.912}$, consecutive velocity cosine $\mathbf{0.995}$. \textbf{(d)}~Smooth SLERP crossover across $64$ real $16$-token blocks alongside single-vector concept steering.}
\label{fig:owt_32d}
\end{figure}

\begin{enumerate}
    \item \textbf{Do the same coordinate axes work on unseen text? (Spectrum \& transfer).}
    We encode $32{,}768$ held-out $4$-token patches from both OpenWebText and unseen FineWeb, compute the $32\times 32$ covariance matrix of each, and compare their eigenvalues and principal axes. Both corpora share nearly identical spectra (OWT: $r_{\mathrm{eff}}=22.26/32$, $\mathrm{PR}=19.22$, $\lambda_1/\mathrm{med}=3.46$; FineWeb: $r_{\mathrm{eff}}=21.69/32$, $\mathrm{PR}=18.47$, $\lambda_1/\mathrm{med}=3.92$) and nearly the exact same principal subspace (mean squared overlap $\mathbf{0.947}$ for top-$8$, $\mathbf{0.972}$ for top-$16$, and $\mathbf{0.949}$ for top-$22$ axes). Neighboring patches are also nearly uncorrelated in time ($|\mathrm{corr}(E_k, E_{k+\ell})| \le 0.015$ for lags $\ell \in \{1,2,4,8,16\}$).

    \item \textbf{Are generative paths actually straight and smooth? (Laminarity).}
    To check that generation does not hit a sudden ``cryptographic cliff,'' we measure the denoiser's normalized error $\mathrm{MMSE}_r(s)/D$ at $17$ noise levels from pure noise ($s=0$) to the endpoint ($s_{\max}$). It drops smoothly and monotonically from $1.019$ to $0.092$. We then integrate $64$ unconditional $128$-token trajectories with $32$ Heun steps and ask how close each path is to a straight line: the ratio of net displacement to total path length averages $\mathbf{0.9115}$ (median $0.9165$, q10--q90 $[0.873, 0.944]$), and the velocity direction barely changes from step to step (mean $\cos(v_k, v_{k+1}) = \mathbf{0.9950}$).

    \item \textbf{Do similar phrases live near each other? (Local neighborhoods).}
    If the encoder acted like a hash function, nearest neighbors in latent space would be unrelated strings. Across $16{,}384$ OWT patches, we retrieve the top-$5$ nearest neighbors by cosine similarity: they share $\mathbf{29.5\%}$ of their tokens ($10\times$ above random $2.9\%$) and match on the first token $\mathbf{27.7\%}$ of the time ($32\times$ above random $0.86\%$). For example, \texttt{`, and that is'} sits next to \texttt{`, and what am'} ($0.952$) and \texttt{`, although this was'} ($0.942$), while \texttt{` Mississauga, Ont'} sits next to \texttt{`olkata, Bengal'} ($0.936$) and \texttt{`neft, Russia'} ($0.933$).

    \item \textbf{Can simple linear moves read and edit text? (Probes, steering \& SLERP).}
    We first fit a linear classifier (ridge regression) directly on the raw $32$ coordinates to predict basic surface properties; it achieves AUROC $\mathbf{0.988}$ (\texttt{newline}), $\mathbf{0.967}$ (\texttt{digit}), $\mathbf{0.945}$ (\texttt{punct}), $\mathbf{0.850}$ (\texttt{upper}), and $\mathbf{0.808}$ (\texttt{the}). Next, we compute the average difference vector between positive and negative patches and add it to held-out patches before decoding: a single linear direction flips \texttt{has\_upper} from $0.8\%$ to $\mathbf{88.3\%}$ and \texttt{has\_digit} from $0.4\%$ to $\mathbf{49.6\%}$. Finally, walking along spherical linear interpolations (SLERP) between $64$ pairs of real $16$-token blocks produces a smooth, symmetric transition between the two endpoints with no abrupt jumps (Figure~\ref{fig:owt_32d}d).

    \item \textbf{Where does the encoder spend its signal budget? (Power allocation).}
    Because the average squared coordinate power is fixed to $1$, inspecting which patches receive the highest vs.\ lowest norm $\|E_k\|_2^2/32$ reveals what the encoder prioritizes. The highest-power patches cluster at sentence boundaries, quote openings, and speaker shifts (e.g.\ \texttt{`. While recording "'}, \texttt{` says Hill. "'}, \texttt{` spokesman said. "'}), whereas the lowest-power patches are smooth, predictable continuations (e.g.\ \texttt{`work again moments later'}, \texttt{` just about anywhere else'}).
\end{enumerate}

\subsection{Reasoning, the JEPA Paradox, and Global Constraints}
\label{sec:exp_reason}

Recent continuous latent reasoning models such as StepJEPA~\cite{elshabrawy2026stepjepa} predict future latent states deterministically via MSE regression, relying on auxiliary regularizers (\texttt{SIGReg}~\cite{balestriero2025lejepa}, \texttt{stop\_grad}, or step segmentation) to prevent collapse. However, deterministic MSE regression suffers from the \emph{JEPA Paradox}~\cite{dinh2026jepaparadox}: whenever multiple valid reasoning paths exist, regressing to $\E[E_{t+1} \mid h_t]$ averages across distinct modes.

We evaluate the \emph{same} exact-ELBO \textbf{LLD} framework (from scratch, shared seed, zero external pretraining, zero batch normalization via $s_{\min}$-prior waterfilling) on three official, shortcut-free reasoning domains:
(i)~\textbf{Official ProntoQA 5-hop}~\cite{saparov2023prontoqa} ($9\mathrm{k}$ train / $800$ test random-order fictional ontologies with distractors and multi-parent roots, where checking surface negation in the context yields random $50.8\%$ accuracy);
(ii)~\textbf{Forking Grid Mazes} ($40\mathrm{k}$ train, $4$--$10$ step ID, $11$--$15$ step OOD, and symmetric bimodal forks with two distinct equal-length shortest paths); and
(iii)~\textbf{$9\times 9$ Sudoku} (both synthetic unique puzzles with $28$--$38$ clues and \textbf{Sudoku-Extreme} from \texttt{sapientinc/sudoku-extreme} on $81$ cells).

\paragraph{Architecture Choices (No Heuristic Losses).}
For sequential reasoning (ProntoQA and Mazes), we use the \emph{same} block-causal \textbf{LLD v2} autoencoder--DiT backbone as in open-domain text, with three clean, task-agnostic design choices inside the exact ELBO:
(1)~\emph{Soft embedding context and Tweedie self-conditioning:} past blocks enter the DiT as expected token embeddings under the AE decoder, preserving uncertainty while letting the denoiser refine its own clean-latent estimate across Heun steps.
(2)~\emph{Variable block sizes and RoPE gap randomization:} sampling block sizes from $\{1,2,4\}$ during training removes fixed block-index shortcuts and lets a single checkpoint run either block-parallel (fast, $b=4$) or step-by-step ($b=1$) at inference; randomizing the positional gap between prompt and response keeps OOD chain lengths in-distribution for RoPE.
(3)~\emph{Tied context embeddings and standard regularization:} sharing the AE token embedding matrix with the DiT context encoder alongside dropout/weight decay prevents memorizing small reasoning sets ($9\mathrm{k}$ ProntoQA examples).
For $9\times 9$ Sudoku, where all $81$ cells satisfy global constraints with no causal order, we simply drop the causal block mask and apply the exact same I-MMSE diffusion bidirectionally with self-conditioning.

\begin{table}[h]
\centering
\small
\setlength{\tabcolsep}{4pt}
\caption{Sequential reasoning benchmarks from scratch (exact ELBO, shared seed): \textbf{Official ProntoQA 5-hop} ($n=800$, exact proof accuracy in parentheses) and \textbf{Forking Grid Mazes} ($40\mathrm{k}$ train; ID, OOD, and symmetric fork \texttt{both\_modes@4}). $^\dagger$Maze accuracy / ProntoQA exact proof accuracy ($36.0\%$ answer on ProntoQA when latents are zeroed).}
\label{tab:reasoning}
\resizebox{\textwidth}{!}{%
\begin{tabular}{@{}lccccc@{}}
\toprule
Method (from scratch) & \textbf{ProntoQA 5-hop} & \textbf{Maze ID} & \textbf{Maze OOD} & \textbf{Fork Maze (JEPA Paradox)} & Causal Audit \\
 & acc (exact proof) & ($4$--$10$ steps) & ($11$--$15$ steps) & shortest / valid / \texttt{both\_modes@4} & (\texttt{zero\_lat}) \\
\midrule
Discrete AR (Explicit CoT) & $51.4\%$ (---) & $\mathbf{95.5\%}$ & $\mathbf{52.5\%}$ & $\mathbf{98.7\%}$ / $\mathbf{98.7\%}$ / $66.7\%$ & --- \\
Deterministic MSE-JEPA & $\mathbf{100.0\%}$ (---) & $88.0\%$ & $31.5\%$ & $86.7\%$ / $86.7\%$ / $0.0\%$ & $0.0\%$ \\
LLD v2 (fixed block $=4$, base) & $64.9\%$ ($6.1\%$) & $86.5\%$ & $7.5\%$ & $97.3\%$ / $97.3\%$ / $67.3\%$ & $0.0\%^\dagger$ \\
LLD v2 (var.\ blocks, eval $b=4$) & $\mathbf{100.0\%}$ ($\mathbf{100.0\%}$) & $84.0\%$ & $33.5\%$ & $96.0\%$ / $96.7\%$ / $63.3\%$ & $0.0\%^\dagger$ \\
\textbf{LLD v2 (var.\ blocks, eval $b=1$)} & $\mathbf{100.0\%}$ ($96.9\%$) & $80.0\%$ & $43.0\%$ & $97.3\%$ / $98.0\%$ / $\mathbf{72.7\%}$ & $\mathbf{0.0\%}^\dagger$ \\
\bottomrule
\end{tabular}%
}
\end{table}

Table~\ref{tab:reasoning} reveals a crisp separation across reasoning regimes. On \textbf{Official ProntoQA 5-hop}, Discrete AR memorizes the training set and stalls at random chance ($51.4\%$), whereas \textbf{LLD v2} groks to $\mathbf{100.0\%}$ \textbf{answer and exact verbatim proof accuracy} ($800/800$ at $\tau=0$; $99.9\%$ exact proof even at $\tau=1.0$). Inspection of the learned latents shows textbook reverse waterfilling under $s_{\min}=0.05$: $81.6\%$ of syntactic filler tokens collapse to near-zero energy ($\mathrm{rms}\approx 0.005$), while the $18.4\%$ branching deduction tokens retain full power ($\mathrm{rms}\approx 1.06$--$1.12$). On \textbf{Forking Grid Mazes}, deterministic MSE-JEPA collapses to a single mode ($0.0\%$ \texttt{both\_modes@4}), whereas a \emph{single} \textbf{LLD v2} checkpoint trained with variable blocks and RoPE gap randomization jumps from $7.5\%$ to $33.5\%$ OOD when decoded in parallel ($b=4$) and to $\mathbf{43.0\%}$ OOD with $\mathbf{72.7\%}$ \texttt{both\_modes@4} (surpassing Discrete AR's $66.7\%$) when decoded step-by-step ($b=1$). Zeroing the latents drops Maze accuracy to $0.0\%$ and ProntoQA exact proof accuracy to $0.0\%$ ($36.0\%$ answer).

\begin{table}[h]
\centering
\small
\setlength{\tabcolsep}{6pt}
\caption{Global constraint satisfaction on \textbf{$9\times 9$ Sudoku} ($n=200$, nominal unit-power capacity $C_{\mathrm{chan}}/\mathrm{cell}=1.912 < \ln 9 = 2.197$, shared seed): synthetic unique puzzles ($28$--$38$ clues) and \textbf{Sudoku-Extreme}.}
\label{tab:sudoku}
\begin{tabular}{@{}lccc@{}}
\toprule
Dataset / Method & \texttt{empty\_cell} & \texttt{board\_exact@1} & \texttt{board\_valid@8} \\
\midrule
Synth ($28$--$38$) $\cdot$ Discrete AR & $60.4\%$ & $8.0\%$ & $22.5\%$ \\
Synth ($28$--$38$) $\cdot$ MSE-JEPA & $63.4\%$ & $2.0\%$ & --- \\
Synth ($28$--$38$) $\cdot$ AR-IMMSE + Kailath & $61.1\%$ & $5.5\%$ & $19.0\%$ \\
\textbf{Synth ($28$--$38$) $\cdot$ Bidirectional LLD (SC)} & $\mathbf{99.7\%}$ & $\mathbf{99.0\%}$ & $\mathbf{100.0\%}$ \\
\midrule
Extreme $\cdot$ Discrete AR ($6\mathrm{k}$ steps) & $35.5\%$ & $0.0\%$ & $1.0\%$ \\
\textbf{Extreme $\cdot$ Bidirectional LLD (SC, $n_{\mathrm{Heun}}=4$)} & $69.7\%$ & $41.5\%$ & $\mathbf{64.5\%}$ \\
$\quad +\, n_{\mathrm{Heun}}=8$ (test-time, zero retrain) & $70.4\%$ & $44.0\%$ & --- \\
$\quad +\, n_{\mathrm{Heun}}=16$ (test-time, zero retrain) & $71.3\%$ & $46.0\%$ & --- \\
$\quad +\, n_{\mathrm{Heun}}=32$ (test-time, zero retrain) & $\mathbf{72.1\%}$ & $\mathbf{48.0\%}$ & --- \\
\bottomrule
\end{tabular}
\end{table}

On \textbf{$9\times 9$ Sudoku} (Table~\ref{tab:sudoku}), every causal baseline fails to satisfy global row/column/box constraints ($2.0\%$--$8.0\%$ \texttt{exact@1} on synthetic boards; $0.0\%$ on Sudoku-Extreme). Dropping the causal mask under the exact same ELBO with self-conditioning solves $\mathbf{99.0\%}$ of synthetic boards in one greedy pass ($\mathbf{100.0\%}$ \texttt{valid@8}). On \textbf{Sudoku-Extreme}, the same model reaches $41.5\%$ \texttt{exact@1} ($64.5\%$ \texttt{valid@8}) at $n_{\mathrm{Heun}}=4$ and scales monotonically with test-time ODE depth without retraining: $41.5\% \to 44.0\% \to 46.0\% \to \mathbf{48.0\%}$ as $n_{\mathrm{Heun}}$ doubles from $4$ to $32$. Together, Tables~\ref{tab:reasoning} and~\ref{tab:sudoku} show that the single \textbf{LLD} framework succeeds across deductive logic, multimodal planning, and global constraints---where both Discrete AR and deterministic MSE-JEPA each break down.

\subsection{Preliminary Experiments Beyond Text: Colored Shapes and AFHQ-128}
\label{sec:omni}\label{sec:image_wf}

As preliminary tests that the exact same parameter-free objective extends beyond single-sequence text---with no GAN, LPIPS, vector quantization, or external teacher---we evaluate two proof-of-concept regimes: joint text--image generation with known exact entropy (\textbf{Colored Shapes}) and natural photography from scratch (\textbf{AFHQ-128}).

\paragraph{Controlled Exact-Entropy Joint Text--Image Generation (Colored Shapes).}
A single $21.4\mathrm{M}$-parameter bidirectional DiT over $22$ latent tokens ($6$ text + $16$ image, $\sigma_T = \sigma_I = 0.42$) trained for $8{,}000$ steps on \textbf{Colored Shapes} ($32\times 32$ RGB scenes with $1$--$3$ non-overlapping objects and randomly permuted descriptions, exact analytical entropy $H(X_T, X_I) = 13.07$~nats) approaches the entropy floor with a joint ELBO of $\mathbf{13.5}$--$\mathbf{15.7}$~nats while maintaining near-perfect reconstruction under full end-to-end training ($\lambda=1.0$: $99.5\%$ text / $100.0\%$ $8$-bit RGB). From the same Heun sampler, it unifies \textbf{Joint} generation ($76.8\%$ color / $73.7\%$ object match), \textbf{Text$\to$Image} ($89.1\%$ / $87.8\%$), and \textbf{Image$\to$Text} ($86.5\%$ object match; $34.4\%$ strict string exactness, capped near $55.6\%$ by random object ordering; Table~\ref{tab:omni} and Figure~\ref{fig:omni_samples}).

\begin{table}[h]
\centering
\small
\setlength{\tabcolsep}{5pt}
\caption{Symmetric Joint Omnimodal LLD ($22$ latent tokens, $\sigma_T=\sigma_I=0.42$, $0$ $\beta$-weights) on \textbf{Colored Shapes} ($32\times 32$, exact $H(X_T, X_I) = 13.07$~nats) at $8{,}000$ steps (final $5{,}000$ steps at full end-to-end $\lambda=1.0$).}
\label{tab:omni}
\resizebox{\textwidth}{!}{%
\begin{tabular}{@{}lccccc@{}}
\toprule
Model ($8\mathrm{k}$ steps, $\lambda{=}1.0$) & AE Acc ($T$ / $I$) & Joint ELBO (nats) & \textbf{Joint} (col / obj) & \textbf{T2I} (col / obj) & \textbf{I2T} (obj / exact) \\
\midrule
\textbf{Symmetric Omnimodal LLD} & $\mathbf{99.5\%}$ / $\mathbf{100.0\%}$ & $\mathbf{13.5}$--$\mathbf{15.7}$ & $\mathbf{76.8\%}$ / $\mathbf{73.7\%}$ & $\mathbf{89.1\%}$ / $\mathbf{87.8\%}$ & $\mathbf{86.5\%}$ / $\mathbf{34.4\%}^*$ \\
\bottomrule
\end{tabular}%
}
\vspace{2pt}
{\scriptsize $^*$Strict string exactness is capped near $55.6\%$ by random object ordering.}
\end{table}

\begin{figure}[h]
\centering
\scriptsize
\setlength{\tabcolsep}{4pt}
\begin{tabular}{@{}c@{\hspace{8pt}}c@{\hspace{6pt}}c@{\hspace{6pt}}c@{\hspace{6pt}}c@{}}
\raisebox{0.07\textwidth}{\textbf{T2I Gen}} &
\includegraphics[width=0.17\textwidth]{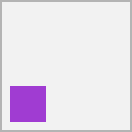} &
\includegraphics[width=0.17\textwidth]{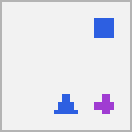} &
\includegraphics[width=0.17\textwidth]{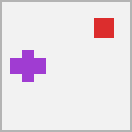} &
\includegraphics[width=0.17\textwidth]{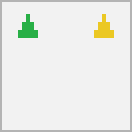} \\
\raisebox{0.07\textwidth}{\textbf{GT / I2T In}} &
\includegraphics[width=0.17\textwidth]{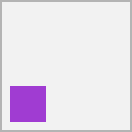} &
\includegraphics[width=0.17\textwidth]{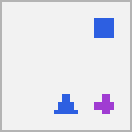} &
\includegraphics[width=0.17\textwidth]{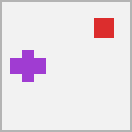} &
\includegraphics[width=0.17\textwidth]{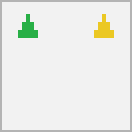} \\[4pt]
\textbf{Prompt} &
\parbox[t]{0.17\textwidth}{\centering\texttt{large purple square bottom left}} &
\parbox[t]{0.17\textwidth}{\centering\texttt{small purple cross bot.\ right, small blue sq.\ top right, small blue tri.\ bot.\ center}} &
\parbox[t]{0.17\textwidth}{\centering\texttt{large purple cross mid.\ left, small red square top right}} &
\parbox[t]{0.17\textwidth}{\centering\texttt{small green tri.\ top left, small yellow tri.\ top right}} \\[32pt]
\textbf{I2T Pred} &
\parbox[t]{0.17\textwidth}{\centering\texttt{large purple square bottom left}} &
\parbox[t]{0.17\textwidth}{\centering\texttt{small blue tri.\ bot.\ center, small yellow cross bot.\ right, small blue sq.\ top right}} &
\parbox[t]{0.17\textwidth}{\centering\texttt{small red square top right, large purple cross mid.\ left}} &
\parbox[t]{0.17\textwidth}{\centering\texttt{small yellow tri.\ top right, small green tri.\ top left}} \\[32pt]
\midrule
\raisebox{0.07\textwidth}{\textbf{Joint Gen}} &
\includegraphics[width=0.17\textwidth]{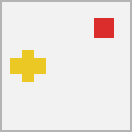} &
\includegraphics[width=0.17\textwidth]{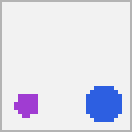} &
\includegraphics[width=0.17\textwidth]{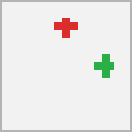} &
\includegraphics[width=0.17\textwidth]{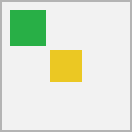} \\[4pt]
\textbf{Joint Text} &
\parbox[t]{0.17\textwidth}{\centering\texttt{large yellow cross mid.\ left, small red square top right}} &
\parbox[t]{0.17\textwidth}{\centering\texttt{large blue circle bot.\ right, small purple circle bot.\ left}} &
\parbox[t]{0.17\textwidth}{\centering\texttt{small red cross top center, small blue cross mid.\ right}} &
\parbox[t]{0.17\textwidth}{\centering\texttt{large green square top left, large yellow square center}} \\
\end{tabular}
\caption{Qualitative examples from the single $22$-token \textbf{Symmetric Joint Omnimodal LLD} model (step $8{,}000$, $\lambda=1.0$). \textbf{Top:} held-out \textbf{T2I} generations alongside ground truth and \textbf{I2T} descriptions produced from the same ground-truth images. \textbf{Bottom:} unconditional \textbf{Joint} $(X_T, X_I)$ pairs sampled simultaneously from pure Gaussian noise.}
\label{fig:omni_samples}
\end{figure}

\begin{figure}[t!]
\centering
\scriptsize
\begin{tabular}{@{}cc@{}}
\includegraphics[width=0.43\textwidth]{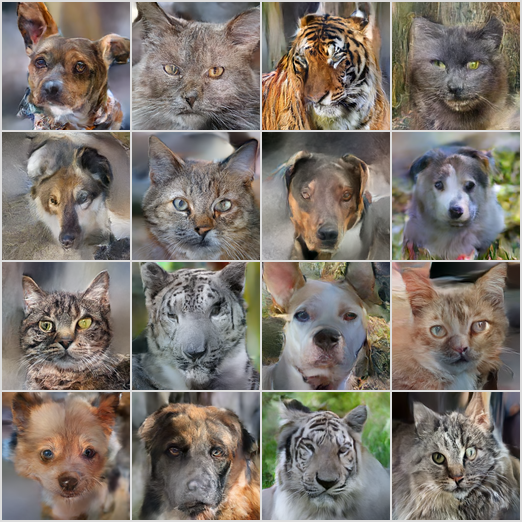} &
\includegraphics[width=0.43\textwidth]{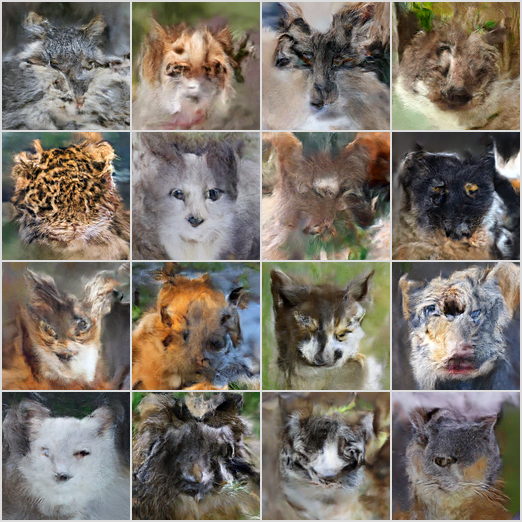} \\[3pt]
(a) \textbf{LLD (local conv decoder)} ($50.6\mathrm{M}$, \textbf{FID-$5\mathrm{k}=26.06$}, $66.7$~imgs/s) &
(b) \textbf{\texttt{PurePixelDiT 19L}} ($51.3\mathrm{M}$, FID-$5\mathrm{k}=115.40$, $41.0$~imgs/s) \\[10pt]
\includegraphics[width=0.43\textwidth]{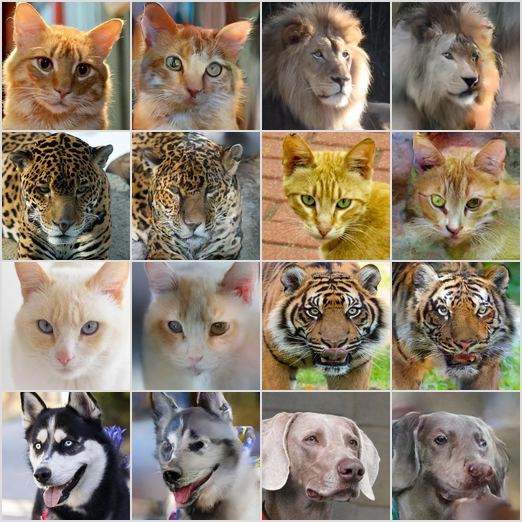} &
\includegraphics[width=0.43\textwidth]{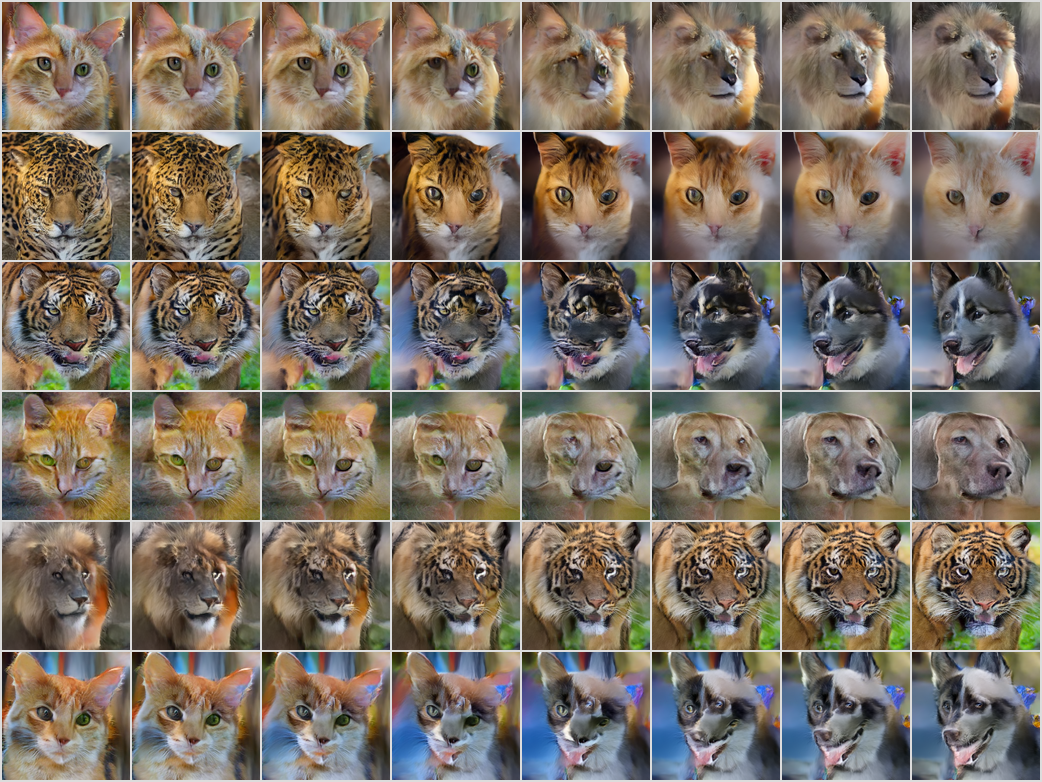} \\[3pt]
(c) Held-out reconstructions (\texttt{GT | Rec}, $\sim 70$~bytes in $Z_{\sigma_z}$) &
(d) $8$-step SLERP morphing between held-out pairs (RMSE $= 0.095$) \\
\end{tabular}
\caption{Qualitative illustration of Laminar Latent Diffusion on \textbf{AFHQ-128} ($128\times 128$, $60\mathrm{k}$ steps from scratch, $32$-step Heun). \textbf{(a--b)}~Equal-budget unconditional generation vs.\ pure pixel diffusion. \textbf{(c)}~Reconstructions from the compressed $64$-token latent. \textbf{(d)}~Smooth SLERP transitions across held-out pairs.}
\label{fig:afhq128}
\end{figure}

\paragraph{Natural Photography (AFHQ-128, preliminary).}
Replacing the discrete decoder with a strictly local conditional I-MMSE diffusion decoder (Remark~\ref{rem:locality}; Table~\ref{tab:image_lld} and Figure~\ref{fig:afhq128}) on \textbf{AFHQ-128}~\cite{choi2020starganv2} ($128\times 128$, $60\mathrm{k}$ steps) achieves \textbf{FID-$5\mathrm{k}=26.06$}---$\mathbf{4.4\times}$ better than an equal-budget $19$-layer pixel DiT ($115.40$) and $1.63\times$ faster ($66.7$ vs.\ $41.0$~imgs/s)---while compressing each photo to $\approx 70$--$100$~bytes ($\sim 23\%$ of channel capacity) and supporting smooth SLERP morphing (RMSE $=0.095$). Note that the local conv decoder records a higher pixel-level \texttt{val BPD} ($3.733$ vs.\ $2.912$) because its restricted receptive field trades low-level pixel likelihood for forcing global layout through $Z_{\sigma_z}$, which dramatically improves perceptual coherence and FID. These results represent an initial proof of concept rather than a tuned image benchmark.

\begin{table}[h]
\centering
\small
\setlength{\tabcolsep}{5pt}
\caption{Preliminary natural-photography experiment on \textbf{AFHQ-128}~\cite{choi2020starganv2} from scratch ($128\times 128$, $32$-step Heun, EDM Inception FID-$5\mathrm{k}$~\cite{karras2022edm}, $1\times\mathrm{H200}$, $60\mathrm{k}$ steps unless noted).}
\label{tab:image_lld}
\begin{tabular}{@{}lcccc@{}}
\toprule
Model (AFHQ-128) & Params & val BPD $\downarrow$ & FID-$5\mathrm{k}$ $\downarrow$ & imgs/s $\uparrow$ \\
\midrule
Pure Pixel DiT ($19\mathrm{L}$, $60\mathrm{k}$) & $51.31\mathrm{M}$ & $\mathbf{2.912}$ & $115.40$ & $41.0$ \\
LLD + $4\mathrm{L}$ DiT Decoder ($30\mathrm{k}$) & $58.64\mathrm{M}$ & $3.101$ & $65.59$ & $\mathbf{92.7}$ \\
\textbf{LLD + Local Conv Decoder ($60\mathrm{k}$)} & $\mathbf{50.64\mathrm{M}}$ & $3.733$ & $\mathbf{26.06}$ & $\mathbf{66.7}$ \\
\bottomrule
\end{tabular}
\end{table}

\clearpage
\section{Conclusion and Future Directions}
\label{sec:conclusion}

We introduced \textbf{Laminar Latent Diffusion} (\textbf{LLD}), a parameter-free variational framework that realizes the vision of a smooth, universal continuous latent substrate~\cite{lecun2022path,huh2024platonic} directly from raw discrete and sensory data. By combining Shannon's Gaussian-channel identity with the I-MMSE relation and Kailath--Girsanov path divergence, the exact ELBO $\calL_{\mathrm{CE}}^{\mathrm{seq}} + \calL_{\mathrm{diff}}^{[s_{\min}, s_{\max}]} + \calL_{\mathrm{prior}}^{(s_{\min})}$ cancels both $I(X;Z_{s_{\max}})$ and $I(X;Z_{s_{\min}})$ identically and penalizes only the structure inaccessible to the generative predictor---eliminating $\beta$-KL tuning, posterior collapse, and cryptographic Gaussianity in a single objective.

Across four empirical fronts, we demonstrated that this smooth continuous substrate works at scale and across modalities, including variational $s_{\min}$-prior power control~\eqref{eq:anti_enc} with no normalization layers: (i)~trained jointly for $524.3\mathrm{B}$ tokens on OpenWebText without freezing the autoencoder, $4$-step distilled \textbf{LLD-DMD} reaches $\mathrm{GenPPL}=26.2$--$32.6$ at high lexical entropy ($H\approx 6.75$--$7.00$) and $235.5\mathrm{k}$~tok/s on $1\times\mathrm{H200}$ ($25.1\times$ faster than Discrete AR; $5.68\times$ faster than full-$1024$ IDLM), its frozen autoencoder transfers \emph{zero-shot} to FineWeb ($6\mathrm{B}$ tokens in $21.4$~min), and on LM1B ($s_{\min}=0.05$, $65.54\mathrm{B}$ tokens) LLD achieves $\mathrm{GenPPL}=83.11$ (\texttt{dtemp=0.0}), $114.81$ (\texttt{dtemp=0.5}), and $279.07$ (categorical \texttt{dtemp=1.0}, matching data entropy $H_{\mathrm{seq}}=4.316$ vs.\ $4.32$); (ii)~geometric probes on the $524.3\mathrm{B}$-token OpenWebText $32\mathrm{D}$ manifold confirm laminar PF-ODE trajectories (straightness $0.912$, consecutive velocity cosine $0.995$), near-identical spectra and principal subspaces on unseen FineWeb (top-$16$ overlap $0.972$), strong local semantic neighborhoods ($10\times$ above random), linear probes up to $\mathrm{AUROC}=0.988$, and single-direction steering (\mbox{\texttt{has\_upper}}: $0.8\% \to 88.3\%$, \mbox{\texttt{has\_digit}}: $0.4\% \to 49.6\%$); (iii)~under the exact same $s_{\min}$-prior ELBO, block-causal \textbf{LLD v2} groks to $100.0\%$ answer and exact verbatim proof accuracy ($800/800$) on official ProntoQA 5-hop (vs.\ $51.4\%$ Discrete AR) and achieves $97.3\%$ shortest-path accuracy with $72.7\%$ \texttt{both\_modes@4} and $43.0\%$ OOD on Forking Grid Mazes (resolving the deterministic JEPA Paradox without \texttt{SIGReg} or \texttt{stop\_grad}), while bidirectional diffusion solves $9\times 9$ Sudoku in parallel ($99.0\%$ \texttt{exact@1} / $100.0\%$ \texttt{valid@8}) and scales monotonically with test-time ODE depth on Sudoku-Extreme ($41.5\% \to 48.0\%$ \texttt{exact@1} for $n_{\mathrm{Heun}}=4\to 32$, vs.\ $0.0\%$ Discrete AR); and (iv)~in preliminary experiments beyond single-sequence text, the conservative multivariate I-MMSE gradient unifies Joint, T2I, and I2T generation near the exact entropy floor on \emph{Colored Shapes} ($13.5$--$15.7$ vs.\ $13.07$~nats), while a nested two-level ELBO with a strictly local conditional I-MMSE decoder improves AFHQ-$128$ FID by $4.4\times$ ($26.06$ vs.\ $115.40$) and sampling speed by $1.63\times$ over an equal-budget pixel Diffusion Transformer trained from scratch.

\paragraph{Ongoing and Future Work.}
This report establishes the mathematical and empirical foundation of Laminar Latent Diffusion, and we plan to actively continue and expand this program along four directions: (1) scaling laminar continuous tokenizers and few-step generators to billion-parameter language models and longer contexts; (2) extending the nested local I-MMSE decoder to high-resolution ($256\times 256+$ and ImageNet) photography and video; (3) unifying natural images, text, and audio inside native interleaved multi-turn omnimodal models trained end-to-end under the same parameter-free ELBO; and (4) investigating deeper continuous-state latent reasoning and test-time compute over smooth trajectories.

\appendix
\section{Full Proofs}
\label{app:proofs}

\subsection{Proof of Proposition~\ref{prop:shannon_id} (Shannon Gaussian-Channel Identity)}
\label{app:proof_prop1}
Since $E_\phi(X)$ has second moment $D$ and $\eta \sim \N(0,I_D)$ is independent, $\E[\|Z_\sigma\|_2^2] = D$, so the cross-entropy of $q_\sigma$ against $\N(0,I_D)$ equals the differential entropy of $\N(0,I_D)$:
\[
    h(q_\sigma) + \KL(q_\sigma \,\|\, \N(0,I_D)) = \frac{D}{2}\ln(2\pi e).
\]
Writing the mutual information $I(X; Z_\sigma)$ in two ways, $h(Z_\sigma) - h(Z_\sigma \mid X) = H(X) - H(X \mid Z_\sigma)$, and substituting $h(Z_\sigma \mid X) = h(\sigma\eta) = \frac{D}{2}\ln(2\pi e \sigma^2)$ yields
\[
    H(X \mid Z_\sigma) + \frac{D}{2}\ln\frac{1}{\sigma^2} = H(X) + \KL\big(q_\sigma \,\|\, \N(0,I_D)\big).
\]
Adding the decoder approximation gap $\E_{q_\sigma}[\KL(p(X\mid Z_\sigma)\,\|\,D_\psi(X\mid Z_\sigma))] = \calL_{\mathrm{CE}}^{\mathrm{seq}} - H(X\mid Z_\sigma)$ gives~\eqref{eq:shannon_id}. \hfill$\square$

\subsection{Proof of Theorem~\ref{thm:elbo} (The General Laminar Latent Diffusion Identity)}
\label{app:proof_thm2}
Let $\hat{E}_{\mathrm{Bayes}}(W_u, u) \coloneqq \E[E \mid W_u] = \E[E \mid \calF_u^W]$, and set $\gamma_{\min} = e^{s_{\min}} - 1$ and $\gamma_{\max} = e^{s_{\max}} - 1$ in SNR time~\eqref{eq:brownian_obs} (for any $0 \le s_{\min} < s_{\max}$ and any encoder with $\E[\|E_\phi(X)\|_2^2] < \infty$).

\emph{Step 1 (Pythagorean split in SNR time).} By orthogonality of conditional expectation, integrating the squared estimation error over $u \in [\gamma_{\min}, \gamma_{\max}]$ splits into two classical terms:
\begin{align}
\label{eq:pythag}
    \frac{1}{2}\int_{\gamma_{\min}}^{\gamma_{\max}} \E\big\|E - \hat{E}_\theta(W_u, u)\big\|_2^2\,du
    &= \underbrace{\frac{1}{2}\int_{\gamma_{\min}}^{\gamma_{\max}} \E\big\|E - \hat{E}_{\mathrm{Bayes}}(W_u, u)\big\|_2^2\,du}_{=\; I(X;\, Z_{s_{\max}}) - I(X;\, Z_{s_{\min}})} \nonumber\\
    &\quad + \underbrace{\frac{1}{2}\int_{\gamma_{\min}}^{\gamma_{\max}} \E\big\|\hat{E}_{\mathrm{Bayes}}(W_u, u) - \hat{E}_\theta(W_u, u)\big\|_2^2\,du}_{=\; \E_{Z_{s_{\min}} \sim q_{s_{\min}}}\!\left[\KL\left(\Ptrue(\cdot \mid Z_{s_{\min}}) \,\|\, \Ptheta(\cdot \mid Z_{s_{\min}})\right)\right]}.
\end{align}
Here the first integral equals $I(E; W_{\gamma_{\max}}) - I(E; W_{\gamma_{\min}}) = I(X; Z_{s_{\max}}) - I(X; Z_{s_{\min}})$ by the Guo--Shamai--Verd\'u \textbf{I-MMSE theorem}~\cite{guo2005immse}. For the second integral, \textbf{Kailath's innovations theorem}~\cite{kailath1968innovations} writes~\eqref{eq:brownian_obs} as the canonical SDE $dW_u = \hat{E}_{\mathrm{Bayes}}(W_u, u)\,du + d\tilde{B}_u$ driven by an $\calF_u^W$-Brownian motion $\bar{B}_u$; comparing $\Ptrue$ against $\Ptheta$ conditioned on a shared start $Z_{s_{\min}} \sim q_{s_{\min}}$ via \textbf{Girsanov's theorem}~\cite{girsanov1960transforming,liptser1977statistics} yields the expected conditional path-space KL divergence identically.

\emph{Step 2 (Prior term at $s_{\min}$ and KL chain rule).} Decomposing the expected conditional KL divergence of the Gaussian channel at $s_{\min}$ gives
\begin{align*}
    \calL_{\mathrm{prior}}^{(s_{\min})}(\phi)
    &= \E_X\!\big[\KL\big(q(Z_{s_{\min}} \mid X) \,\|\, \N(0, I_D)\big)\big] \\
    &= \E_X\!\Big[\KL\big(q(Z_{s_{\min}} \mid X) \,\|\, q_{s_{\min}}\big)\Big] + \KL\big(q_{s_{\min}} \,\|\, \N(0, I_D)\big) \\
    &= I(X; Z_{s_{\min}}) + \KL\big(q_{s_{\min}} \,\|\, \N(0, I_D)\big).
\end{align*}
The closed-form KL between $\N(\alpha_{\min} e, \sigma_{\min}^2 I_D)$ and $\N(0, I_D)$ gives~\eqref{eq:smin_prior} (note that at $s_{\min}=0$, $\alpha_0=0$ and $\sigma_0=1$, so $\calL_{\mathrm{prior}}^{(0)} \equiv 0$, $I(X; Z_0) = 0$, and $q_0 = \N(0,I_D)$). By the chain rule of KL divergence for path laws starting from $q_{s_{\min}}$ (under $\Ptrue^{[s_{\min}, s_{\max}]}$) and $\N(0, I_D)$ (under $\Ptheta^{[s_{\min}, s_{\max}]}$),
\[
    \KL\big(q_{s_{\min}} \,\|\, \N(0, I_D)\big)
    + \E_{Z_{s_{\min}} \sim q_{s_{\min}}}\!\Big[\KL\big(\Ptrue(\cdot \mid Z_{s_{\min}}) \,\|\, \Ptheta(\cdot \mid Z_{s_{\min}})\big)\Big]
    = \KL\big(\Ptrue^{[s_{\min}, s_{\max}]} \,\|\, \Ptheta^{[s_{\min}, s_{\max}]}\big).
\]

\emph{Step 3 (Variance-preserving change of variables and exact cancellation).} Substituting $u = e^s - 1$ ($du = e^s ds = \sigma_s^{-2} ds$) and observing that $E = \alpha_s Z_s + \sigma_s r_s$ gives $E - \hat{E}_\theta = \sigma_s\big(r_s - f_\theta(Z_s, s)\big)$. The factor $\sigma_s^2$ cancels the Jacobian $\sigma_s^{-2}$ identically:
\[
    \frac{1}{2}\int_{\gamma_{\min}}^{\gamma_{\max}} \E\big\|E - \hat{E}_\theta(W_u, u)\big\|_2^2\,du
    = \frac{1}{2}\int_{s_{\min}}^{s_{\max}} \E\big\|r_s - f_\theta(Z_s, s)\big\|_2^2\,ds
    = \calL_{\mathrm{diff}}^{[s_{\min}, s_{\max}]}(\phi, \theta).
\]
Finally, adding $\calL_{\mathrm{CE}}^{\mathrm{seq}}(\phi,\psi) = H(X) - I(X; Z_{s_{\max}}) + \mathrm{DecGap}(\phi,\psi)$ to $\calL_{\mathrm{diff}}^{[s_{\min}, s_{\max}]} + \calL_{\mathrm{prior}}^{(s_{\min})}$ cancels both $I(X; Z_{s_{\max}})$ and $I(X; Z_{s_{\min}})$ identically, yielding~\eqref{eq:anti_enc}. \hfill$\square$

\subsection{Proof of Proposition~\ref{prop:causal_elbo} (Block-Causal Chain-Rule ELBO)}
\label{app:proof_prop3}
Applying Theorem~\ref{thm:elbo} conditionally given $c_{m-1}$ yields $I(E^{(m)}; Z_\sigma^{(m)} \mid c_{m-1}) + \KL(\Ptrue^{(m)} \| \Ptheta^{(m)})$ for block $m$. Because $c_{m-1} = g(Z_\sigma^{(<m)})$ is deterministic in $Z_\sigma^{(<m)}$ and $\eta^{(m)}$ is independent of $(X, Z_\sigma^{(<m)})$, we have $h(Z_\sigma^{(m)} \mid E^{(m)}, c_{m-1}) = h(\sigma\eta^{(m)}) = h(Z_\sigma^{(m)} \mid E^{(m)}, Z_\sigma^{(<m)})$, hence
\begin{align*}
    I(E^{(m)}; Z_\sigma^{(m)} \mid c_{m-1})
    &= I(E^{(m)}; Z_\sigma^{(m)} \mid Z_\sigma^{(<m)}) + \big[h(Z_\sigma^{(m)} \mid c_{m-1}) - h(Z_\sigma^{(m)} \mid Z_\sigma^{(<m)})\big] \\
    &= I(X; Z_\sigma^{(m)} \mid Z_\sigma^{(<m)}) + I(Z_\sigma^{(m)}; Z_\sigma^{(<m)} \mid c_{m-1}).
\end{align*}
Summing over $m=1,\dots,M$ recovers $I(X; Z_\sigma) + \Delta_{\mathrm{ctx}}$ by the chain rule of mutual information, and adding $\calL_{\mathrm{CE}}^{\mathrm{seq}}(\phi,\psi)$ cancels $I(X; Z_\sigma)$ identically (the $s_{\min} > 0$ case follows identically by applying Appendix~\ref{app:proof_thm2} per block).\nolinebreak\hfill$\square$

\subsection{Proof Sketch: Path-Independent Joint Omnimodal ELBO}
\label{app:proof_omni}
Fix any monotone path $\gamma(u) = (s_1(u), \dots, s_M(u))$ from $\mathbf{0}$ to $\mathbf{s}_{\max}$. Writing $u_m(u) = e^{s_m(u)} - 1$ defines $M$ independent Brownian observation channels $W_{u_m}^{(m)} = u_m E^{(m)} + B_{u_m}^{(m)}$ driven along the joint clock $u \in [0, 1]$. By orthogonality of conditional expectation and the same variance-preserving change of variables as in Appendix~\ref{app:proof_thm2}, for every $u \in [0, 1]$ and $m \in \{1, \dots, M\}$,
\begin{align*}
    \frac{1}{2}\dot{s}_m(u)\,\E\big\|r_{s_m}^{(m)} - f_\theta^{(m)}(\mathbf{Z}_{\gamma(u)}, \gamma(u))\big\|_2^2
    &= \frac{1}{2}\dot{s}_m(u)\,\E\big\|r_{s_m}^{(m)} - \E[r_{s_m}^{(m)} \mid \mathbf{Z}_{\gamma(u)}]\big\|_2^2 \\
    &\quad + \frac{1}{2}\dot{s}_m(u)\,\E\big\|\E[r_{s_m}^{(m)} \mid \mathbf{Z}_{\gamma(u)}] - f_\theta^{(m)}(\mathbf{Z}_{\gamma(u)}, \gamma(u))\big\|_2^2.
\end{align*}
Summing over $m=1,\dots,M$ and integrating over $u \in [0,1]$, the first term equals $\int_\gamma \nabla_{\mathbf{s}} I(X; \mathbf{Z}_{\mathbf{s}}) \cdot d\mathbf{s} = I(X; \mathbf{Z}_{\boldsymbol{\sigma}}) - I(X; \mathbf{Z}_{\mathbf{0}}) = I(X; \mathbf{Z}_{\boldsymbol{\sigma}})$ by the conservative multivariate I-MMSE gradient (independent of $\gamma$), while the second term equals $\KL(\Ptrue^\gamma \| \Ptheta^\gamma)$ by Kailath--Girsanov along $\gamma$. Defining the factorized joint decoder $D_\psi(X \mid \mathbf{Z}_{\boldsymbol{\sigma}}) \coloneqq \prod_{m=1}^M D_{\psi_m}^{(m)}(X^{(m)} \mid Z_{\sigma_m}^{(m)})$, we have
\[
    \sum_{m=1}^M \calL_{\mathrm{CE}}^{(m)}(\phi_m, \psi_m)
    = \E\!\left[-\ln D_\psi(X \mid \mathbf{Z}_{\boldsymbol{\sigma}})\right]
    = H(X \mid \mathbf{Z}_{\boldsymbol{\sigma}}) + \E_{\mathbf{Z}_{\boldsymbol{\sigma}}}\!\big[\KL\big(p(X \mid \mathbf{Z}_{\boldsymbol{\sigma}}) \,\|\, D_\psi(X \mid \mathbf{Z}_{\boldsymbol{\sigma}})\big)\big].
\]
Adding $I(X; \mathbf{Z}_{\boldsymbol{\sigma}}) + \KL(\Ptrue^\gamma \| \Ptheta^\gamma)$ cancels $I(X; \mathbf{Z}_{\boldsymbol{\sigma}})$ identically via $H(X \mid \mathbf{Z}_{\boldsymbol{\sigma}}) + I(X; \mathbf{Z}_{\boldsymbol{\sigma}}) = H(X)$, and taking expectation over $\gamma \sim \pi$ yields the path-independent joint ELBO
\begin{equation*}
    \sum_{m=1}^M \calL_{\mathrm{CE}}^{(m)} + \E_{\gamma \sim \pi}\big[\calL_{\mathrm{diff}}^\gamma\big]
    = H(X) + \E_{\gamma \sim \pi}\!\big[\KL(\Ptrue^\gamma \,\|\, \Ptheta^\gamma)\big] + \mathrm{DecGap}_{\mathrm{joint}}. \tag*{$\square$}
\end{equation*}

\subsection{Proof Sketch: Nested Two-Level Laminar ELBO}
\label{app:proof_nested}
Conditioned on $Z_{\sigma_z}$, the pixel noise $\eta_y$ is independent of $(X, Z_{\sigma_z})$, so applying Theorem~\ref{thm:elbo} to the conditional pixel channel $Y_{s_y} = \alpha_{s_y}\tilde{X} + \sigma_{s_y}\eta_y$ (with normalized pixels $\tilde{X}$) yields
\[
    \calL_{\mathrm{diff}}^{(y)}(\phi,\psi) = I(X; Y_{\sigma_y} \mid Z_{\sigma_z}) + \E_{Z_{\sigma_z}}\!\big[\KL(\Ptrue^{(y \mid Z_{\sigma_z})} \,\|\, \Ptheta^{(y \mid Z_{\sigma_z})})\big].
\]
Writing $\calL_{\mathrm{end}}(\phi,\psi) = H(X \mid Y_{\sigma_y}, Z_{\sigma_z}) + \mathrm{DecGap}_{\mathrm{end}}(\phi,\psi)$ and adding $\calL_{\mathrm{diff}}^{(y)}$ cancels $I(X; Y_{\sigma_y} \mid Z_{\sigma_z})$ identically via $H(X \mid Y_{\sigma_y}, Z_{\sigma_z}) + I(X; Y_{\sigma_y} \mid Z_{\sigma_z}) = H(X \mid Z_{\sigma_z})$. Finally, adding $\calL_{\mathrm{diff}}^{(z)}(\phi,\theta) = I(X; Z_{\sigma_z}) + \KL(\Ptrue^{(z)} \| \Ptheta^{(z)})$ cancels $I(X; Z_{\sigma_z})$ identically via $H(X \mid Z_{\sigma_z}) + I(X; Z_{\sigma_z}) = H(X)$, giving the nested two-level ELBO
\begin{equation*}
    \calL_{\mathrm{end}} + \calL_{\mathrm{diff}}^{(y)} + \calL_{\mathrm{diff}}^{(z)}
    = H(X) + \KL\big(\Ptrue^{(z)} \,\|\, \Ptheta^{(z)}\big) + \E_{Z_{\sigma_z}}\!\big[\KL(\Ptrue^{(y \mid Z_{\sigma_z})} \,\|\, \Ptheta^{(y \mid Z_{\sigma_z})})\big] + \mathrm{DecGap}_{\mathrm{end}}. \tag*{$\square$}
\end{equation*}

\bibliographystyle{plainnat}
\bibliography{references}

\end{document}